\documentclass[10pt,a4paper]{article}
\usepackage{icwm-style}
\usepackage{tikz}
\usepackage{fontawesome5}
\usepackage{algorithm}
\usepackage{algpseudocode}
\usepackage{microtype}
\title{Tool-JEPA: Tool Selection and CPU-Efficient \mbox{Fallback Prediction} for Reliable \mbox{Simulation-Based Question Answering}}
\author{Yuxin Zi\textsuperscript{1}, Ashraf Abdul-Muumin\textsuperscript{2}, Tarun Kumar\textsuperscript{1}, Suparna Bhattacharya\textsuperscript{1}, \mbox{Kaushik Roy\textsuperscript{2}, Martin Foltin\textsuperscript{1}}}
\affiliations{\textsuperscript{1}HPE Labs \qquad \textsuperscript{2}University of Alabama\qquad {\small\href{https://thicckthonker.github.io/Tool-JEPA/}{\faGlobe\,\underline{Project website}}\enspace$\cdot$\enspace\href{https://github.com/ThicckThonker/Tool-JEPA}{\faGithub\,\underline{GitHub}}}}
\begin{document}
\twocolumn[{
\begin{paperheader}
  \begin{abstract}
    In live operations such as retail fulfillment, operators need rapid answers to changing \textit{what-if} questions without rebuilding query scripts on the fly. Simulation question answering agents use simulator states to answer these questions. When an agent has limited tool slots and must choose tools before a question arrives, its choices determine which requests require additional computation. We study how tool selection affects answer reliability and the CPU time needed for fallback prediction. We compare selection by historical frequency, direct selection from observations and selection guided by predicted questions. For unresolved requests, we compare two types of fallback predictors. Direct predictors estimate the target required by the question from the available inputs. Latent predictors first predict a compact representation and then decode the target from it. Across four benchmarks, frequency-based selection leads on the observed question mix when all policies can use the same fallback. Both observation-based policies narrow the gap as more questions require operations that were uncommon during development. When acquiring the fallback can cost a slot, frequency-based selection returns more correct answers overall than direct selection. It also uses more fallback computation and has a higher error rate among returned answers. A latent predictor uses the least CPU time per forecast in separate timing experiments. Direct predictors lead on discrete and text questions in matched single-stage comparisons, while a latent predictor leads on physical questions. Reusing a forecast can reduce computation, yet higher average accuracy can conceal errors in a property essential to a decision. Agents should select tools and predictors together, accounting for CPU cost and how reliably they supply all the answers a decision requires.
  \end{abstract}
\end{paperheader}
}]
\section{Introduction}
\label{sec:introduction}
\setlength{\textfloatsep}{6pt plus 1pt minus 1pt}
\setlength{\dbltextfloatsep}{6pt plus 1pt minus 1pt}
\setlength{\intextsep}{5pt plus 1pt minus 1pt}
\setlength{\floatsep}{5pt plus 1pt minus 1pt}
\captionsetup{skip=3pt}
In retail fulfillment, an operator deciding whether to accept a new order may need to know both whether an item will be available at dispatch and how many units will remain after the order ships. A simulation question answering (QA) agent can derive both answers from projected inventory. A tool that checks availability alone, however, cannot supply the remaining count. As the mix of questions changes, tools selected on the basis of past requests may leave the operator without information needed for the same decision.
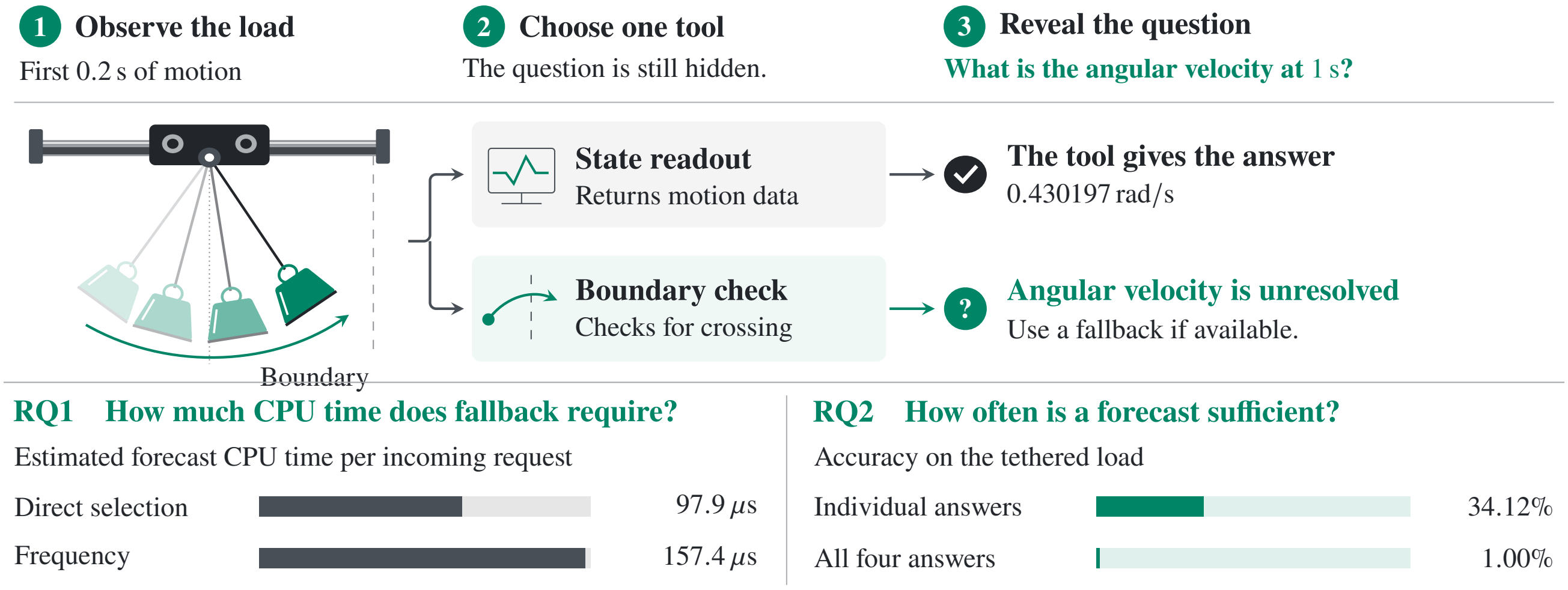
\begin{figure*}[!htb]
    \centering
    \resizebox{\linewidth}{!}{%
    \begin{tikzpicture}[x=1cm,y=.88cm,font=\rmfamily\small,text=Ink,>=stealth,
      lead/.style={anchor=west,font=\rmfamily\bfseries\normalsize,inner sep=0pt},
      route/.style={->,line width=.85pt,draw=Slate,rounded corners=2pt},
      title/.style={font=\rmfamily\bfseries\small,text=Crimson},
      cell/.style={align=center,fill=white,rounded corners=2pt,inner sep=4pt}]
    \foreach \xx/\id/\lab in {.42/1/Observe the load,5.51/2/Choose one tool,11.02/3/Reveal the question}{
      \node[circle,fill=Crimson,text=white,font=\rmfamily\bfseries\small,inner sep=0pt,minimum size=4.8mm] at (\xx,-.30) {\id};
      \node[lead] at (\xx+.39,-.30) {\lab};}
    \node[anchor=west] at (.06,-.88) {First $0.2\,\mathrm{s}$ of motion};
    \node[anchor=west] at (5.14,-.88) {The question is still hidden.};
    \node[anchor=west,text=Crimson,font=\rmfamily\bfseries\small] at (10.66,-.88) {What is the angular velocity at $1\,\mathrm{s}$?};
    \draw[Slate!45] (.12,-1.29)--(17.78,-1.29);
    \begin{scope}[shift={(2.36,-2.01)}]
      \fill[Slate!55] (-2.01,.23) rectangle (2.01,.02);
      \fill[Ink!85] (-2.01,.13) rectangle (2.01,.04);
      \draw[white,thin] (-2,.19)--(2,.19);
      \foreach \xx in {-1.99,1.99}{\fill[Slate,rounded corners=.7pt] (\xx-.08,-.08) rectangle (\xx+.08,.37);}
      \fill[Ink,rounded corners=2pt] (-.69,-.10) rectangle (.69,.43);
      \foreach \xx in {-.42,.42}{\fill[Slate!45] (\xx,.18) circle (.123);\fill[Ink] (\xx,.18) circle (.066);}
      \draw[densely dotted,Slate!65] (0,0)--(0,-2.69);
      \draw[Slate!60,dashed] (1.88,.02)--(1.88,-2.61);
      \node[font=\rmfamily\small,anchor=east] at (1.96,-2.89) {Boundary};
      \draw[route,Crimson] (-123:2.60) arc[start angle=-123,end angle=-52,radius=2.60];
      \foreach \ang/\shade in {-36/17,-15/33,9/57,34/100}{
        \begin{scope}[rotate=\ang]
          \draw[Ink!\shade,line width=.85pt] (0,0)--(0,-1.76);
          \draw[Crimson!\shade,line width=.9pt] (0,-1.83) circle (.106);
          \fill[Crimson!\shade,rounded corners=1pt] (-.22,-1.89)--(.22,-1.89)--(.35,-2.36)--(-.35,-2.36)--cycle;
          \draw[white,line width=.7pt] (-.19,-1.97)--(-.264,-2.27);
          \draw[Ink!\shade,line width=.9pt] (-.35,-2.37)--(.35,-2.37);
        \end{scope}}
      \fill[Slate] (0,0) circle (.13);\fill[white] (0,0) circle (.054);
    \end{scope}
    \draw[route] (4.64,-3.10)--(4.89,-3.10)|-(5.28,-2.23);
    \draw[route] (4.89,-3.10)|-(5.28,-3.98);
    \foreach \yy/\tool/\action/\tone in {2.23/State readout/Returns motion data/Slate,3.98/Boundary check/Checks for crossing/Crimson}{
      \fill[\tone!6,rounded corners=3pt] (5.37,-\yy+.69) rectangle (10.12,-\yy-.69);
      \node[lead] at (6.55,-\yy+.21) {\tool};
      \node[anchor=west,inner sep=0pt] at (6.55,-\yy-.27) {\action};
      \draw[route,\tone] (10.16,-\yy)--(10.68,-\yy);}
    \draw[Slate,rounded corners=1pt] (5.56,-1.89) rectangle (6.32,-2.47);
    \draw[Slate] (5.94,-2.47)--(5.94,-2.61) (5.71,-2.61)--(6.17,-2.61);
    \draw[Crimson,thick] (5.61,-2.21)--(5.76,-2.21)--(5.85,-2.35)--(5.99,-2.00)--(6.10,-2.21)--(6.25,-2.21);
    \draw[Slate,dashed] (6.05,-3.54)--(6.05,-4.40);
    \draw[route,Crimson] (5.56,-4.12) to[bend left=38] (6.35,-3.87);
    \fill[Crimson] (5.56,-4.12) circle (2pt);
    \fill[Ink] (11.03,-2.23) circle (.245);
    \draw[white,line width=1.3pt] (10.91,-2.22)--(11,-2.32)--(11.16,-2.12);
    \node[lead] at (11.50,-2.02) {The tool gives the answer};
    \node[anchor=west,inner sep=0pt] at (11.50,-2.50) {$0.430197\,\mathrm{rad/s}$};
    \node[circle,fill=Crimson,text=white,font=\rmfamily\bfseries\small,minimum size=4.9mm,inner sep=0pt] at (11.03,-3.98) {?};
    \node[lead,text=Crimson] at (11.50,-3.77) {Angular velocity is unresolved};
    \node[anchor=west,inner sep=0pt] at (11.50,-4.25) {Use a fallback if available.};
    \draw[Slate!50] (0,-4.94)--(17.9,-4.94);
    \draw[Slate!45] (8.98,-5.11)--(8.98,-7.58);
    \node[lead,text=Crimson] at (.10,-5.35) {RQ1\quad How much CPU time does fallback require?};
    \node[lead,text=Crimson] at (9.27,-5.35) {RQ2\quad How often is a forecast sufficient?};
    \node[anchor=west] at (0,-5.94) {Estimated forecast CPU time per incoming request};
    \node[anchor=west] at (9.17,-5.94) {Accuracy on the tethered load};
    \foreach \y/\name/\w/\val in {6.56/Direct selection/2.325/{97.9},7.23/Frequency/3.738/{157.4}}{
      \node[anchor=west] at (0,-\y) {\name};
      \fill[Slate!14] (2.93,-\y+.13) rectangle (6.73,-\y-.13);
      \fill[Slate] (2.93,-\y+.13) rectangle ++(\w,-.26);
      \node[anchor=east] at (8.77,-\y) {$\val\,\mu\mathrm{s}$};}
    \foreach \y/\name/\w/\val in {6.56/Individual answers/1.2285/{34.12},7.23/All four answers/.036/{1.00}}{
      \node[anchor=west] at (9.17,-\y) {\name};
      \fill[Crimson!12] (12.53,-\y+.13) rectangle (16.13,-\y-.13);
      \fill[Crimson] (12.53,-\y+.13) rectangle ++(\w,-.26);
      \node[anchor=east] at (17.90,-\y) {$\val\%$};}
    \end{tikzpicture}}
    \caption{\textbf{Choosing a tool before the question arrives.} With the dynamics available, only the state readout gives the requested angular velocity of the load~\citep{simphysqa2026}. The two panels summarize separate experiments. With limited fallback access, changing the policy changes the CPU demand of the same four-stage JEPA predictor. In the reuse study, JEPA with standardized ridge decoding answers 273 of 800 questions correctly but supplies all four answers for only 2 of 200 states.}
    \label{fig:intro_figure}
\end{figure*}
An agent that knows the question can select operations suited to the request~\citep{zhuang2023toolqa,qin2024toolllm}. We study agents that must commit to at most $K$ additional tools before seeing the question. In Figure~\ref{fig:intro_figure}, an agent that selects a boundary check and subsequently receives a question about angular velocity must rely on a learned fallback predictor or abstain. Each prediction consumes CPU time, so a limit on tool slots also affects the computation needed to answer incoming requests.
\par\medskip\noindent\textbf{The research gap.} A compact representation of a future state can preserve the information needed to plan an action~\citep{hafner2019planet,hansen2022td,maes2026lewm}. In simulation QA, which information the predictor must preserve depends on what the selected tools can already supply. A tool for a frequent request may save many forecasts, whereas a tool for a less frequent request may prevent errors on a property that is difficult to predict. Evaluating a predictor in isolation cannot establish which choice provides more reliable answers within a CPU budget.
\par\noindent\textbf{Research questions.} We introduce \textbf{Tool-JEPA}, a framework for evaluating tool selection policies together with fallback predictors. We use the recorded workloads to assess which combinations meet a given CPU budget. We study inventory updates in Plancraft~\citep{dagan2025plancraft}, action consequences in ScienceWorld~\citep{wang2022scienceworld}, object interactions in CLEVRER~\citep{yi2020clevrer} and physical motion in SimPhysQA~\citep{simphysqa2026}. On the same unresolved requests, direct predictors estimate the outcome needed to answer the question, while latent predictors such as the joint-embedding predictive architecture (JEPA) first predict a compact representation and decode the outcome from it.
\par\noindent\textbf{RQ1.} With limited tool slots, how does tool selection affect answer coverage, reliability and the CPU time required for fallback prediction?
\par\noindent\textbf{RQ2.} How do direct and latent fallback predictors compare in CPU cost and accuracy, and how often does one forecast answer all questions required for a decision?
The rest of this paper is organized as follows. Section~\ref{sec:related-work} reviews related work. Sections~\ref{sec:problem-setup} and~\ref{sec:method} formulate the problem and describe the method. Section~\ref{sec:experiments} presents the experimental design. Sections~\ref{sec:results-rq1} and~\ref{sec:results-rq2} address RQ1 and RQ2, respectively. Section~\ref{sec:conclusion} discusses implications and limitations, and Section~\ref{sec:final} concludes.
\begin{contributionsbox}
\textcolor{Crimson}{\textbf{Contributions.}}
\begin{enumerate}[label=\textcolor{Crimson}{\bfseries\arabic*.},leftmargin=1.4em,labelsep=0.4em,topsep=1pt,itemsep=2pt]
    \item \textbf{Connecting tool selection to CPU demand and reliability.} We separate the fraction of requests requiring prediction from the CPU cost of each forecast. This distinction explains how selection by historical frequency can yield more correct answers overall while consuming more CPU time and increasing the error rate among returned answers.
    \item \textbf{Assessing whether a forecast supports a decision.} We distinguish accuracy on individual questions from the probability that one forecast supplies every required answer. On a tethered load, a gain in overall accuracy conceals a loss on angular velocity. Changing how we recover physical quantities from the same forecasts can also reverse the ranking of the predictors.
\end{enumerate}
\end{contributionsbox}
\section{Related Work}\label{sec:related-work}
\titleformat{\subsection}[runin]{\normalsize\bfseries}{\thesubsection}{0.5em}{}[.]
\titlespacing*{\subsection}{0pt}{7pt plus 1pt}{0.5em}
Choosing tools before a question arrives links two problems that arise separately in prior work. The agent must anticipate which operations it will need and determine which properties it can reliably predict if those operations are unavailable (Table~\ref{tab:prior-work}).
\subsection{Tool Selection Before the Question Arrives}
ToolQA and ToolLLM give the agent a question or instruction before it chooses an operation~\citep{zhuang2023toolqa,qin2024toolllm}. Earlier commitments require the agent to anticipate what a later request will require. For example, StreamMem limits which video observations the agent can retain~\citep{yang2025streammem}. In our setting the observations remain available, but a limit on tools restricts how the agent can use them. This distinction changes the interpretation of abstention. In selective classification, a classifier can withhold an answer when confidence is low~\citep{geifman2017selective}. Here a missing operation can prevent an answer even when the predictor would have been correct.
\subsection{Properties Required for a Decision}
The value equivalence principle explains why two models can support the same decisions even if they predict different states. They need only agree on the Bellman updates for the policies and value functions under consideration~\citep{grimm2020value}. PlaNet and TD-MPC use learned dynamics to evaluate candidate actions~\citep{hafner2019planet,hansen2022td}, while NeSyS combines neural and symbolic evidence to rank possible transitions~\citep{zhao2026nesys}. In each case, the decision determines which distinctions matter. In simulation QA that criterion may be unknown when the agent chooses its tools. Two forecasts may agree on whether a load crosses a boundary but differ in angular velocity by more than the operator can tolerate.
\subsection{Reusing a Forecast Across Questions}
I-JEPA predicts representations of hidden image regions from visible context~\citep{assran2023ijepa}. LeWorldModel extends this principle to physical dynamics for planning~\citep{maes2026lewm}. A shared representation offers a computational benefit when an agent can recover several properties without repeating the forecast. Assessing that benefit requires a criterion for success across questions~\citep{schaeffer2023emergent}. CLEVRER distinguishes correct options from complete answers~\citep{yi2020clevrer}, and GQA tests consistency across logically related questions~\citep{hudson2019gqa}. We ask how often all properties needed for one decision are correct together. We pair predictions on the same requests~\citep{peyrard2021paired} and examine how weighting requests or domains affects the comparison~\citep{rofin2023vote}.\par
\section{Problem Formulation}\label{sec:problem-setup}
\setlength{\jot}{1pt}
\setlength{\abovedisplayskip}{3pt plus 1pt minus 1pt}
\setlength{\belowdisplayskip}{3pt plus 1pt minus 1pt}
\setlength{\abovedisplayshortskip}{1pt plus 1pt}
\setlength{\belowdisplayshortskip}{2pt plus 1pt}
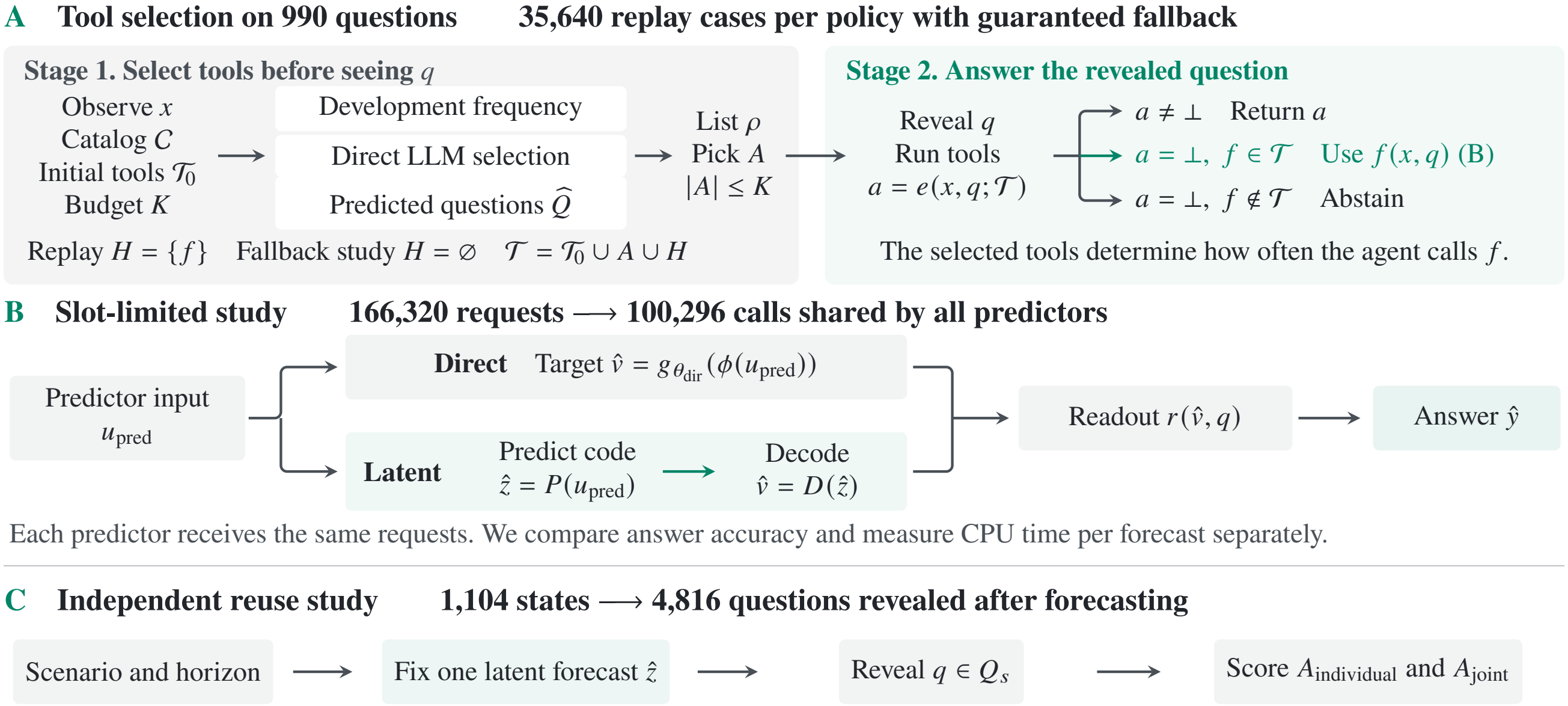
\begin{figure*}[!htb]
\centering
\resizebox{\textwidth}{!}{%
\begin{tikzpicture}[x=1cm,y=.90cm,>=stealth,font=\rmfamily\small,text=Ink,
 titlex/.style={anchor=west,inner sep=0pt,font=\rmfamily\bfseries\normalsize},
 txt/.style={anchor=west,inner sep=0pt},
 arr/.style={draw=Slate,->,line width=.85pt,rounded corners=2pt},
 stepno/.style={circle,fill=Crimson,text=white,font=\rmfamily\bfseries\small,minimum size=5mm,inner sep=0pt},
 block/.style={fill=Slate!7,rounded corners=2pt,align=center,inner sep=4pt,minimum height=.74cm}]
\node[titlex] at (0,0) {\textcolor{Crimson}{A}\quad Tool selection on 990 questions\qquad 35,640 replay cases per policy with guaranteed fallback};
\fill[Slate!6,rounded corners=3pt] (0,-.34) rectangle (9.12,-3.38);
\fill[Crimson!5,rounded corners=3pt] (9.42,-.34) rectangle (17.9,-3.38);
\node[txt,text=Slate] at (.23,-.68) {\textbf{Stage 1. Select tools before seeing $q$}};
\node[txt,text=Crimson] at (9.66,-.68) {\textbf{Stage 2. Answer the revealed question}};
\node[align=center] at (1.31,-1.77) {Observe $x$\\Catalog $\mathcal C$\\Initial tools $\mathcal T_0$\\Budget $K$};
\draw[arr] (2.46,-1.74)--(3.0,-1.74);
\foreach \yy/\lab in {1.14/Development frequency,1.74/Direct LLM selection,2.34/Predicted questions $\widehat Q$}{
\node[fill=white,rounded corners=2pt,minimum width=4.03cm,minimum height=.48cm] at (5.13,-\yy) {\lab};}
\draw[arr] (7.24,-1.74)--(7.67,-1.74);
\node[align=center] at (8.32,-1.74) {List $\rho$\\Pick $A$\\$|A|\le K$};
\node[anchor=west] at (.15,-2.98) {Replay $H=\{f\}$\quad Fallback study $H=\varnothing$\quad $\mathcal T=\mathcal T_0\cup A\cup H$};
\draw[arr] (8.97,-1.74)--(9.66,-1.74);
\node[align=center] at (10.83,-1.74) {Reveal $q$\\Run tools\\$a=e(x,q;\mathcal T)$};
\draw[Slate,line width=.85pt] (12.04,-1.74)--(12.34,-1.74);
\draw[arr] (12.34,-1.74)|-(12.83,-1.17);
\draw[arr,draw=Crimson] (12.34,-1.74)--(12.83,-1.74);
\draw[arr] (12.34,-1.74)|-(12.83,-2.31);
\node[txt] at (12.97,-1.17) {$a\ne\bot$\quad Return $a$};
\node[txt,text=Crimson] at (12.97,-1.74) {$a=\bot,\ f\in\mathcal T$\quad Use $f(x,q)$ (B)};
\node[txt] at (12.97,-2.31) {$a=\bot,\ f\notin\mathcal T$\quad Abstain};
\node at (13.66,-2.98) {The selected tools determine how often the agent calls $f$.};
\node[titlex] at (0,-3.76) {\textcolor{Crimson}{B}\quad Slot-limited study\qquad 166,320 requests $\longrightarrow$ 100,296 calls shared by all predictors};
\node[block,minimum width=2.7cm] at (1.42,-5.08) {Predictor input\\$u_{\mathrm{pred}}$};
\draw[arr] (2.81,-5.08)--(3.18,-5.08)|-(3.83,-4.43);
\draw[arr] (3.18,-5.08)|-(3.83,-5.76);
\node[block,minimum width=6.44cm] at (7.14,-4.43) {\textbf{Direct}\quad Target $\hat v=g_{\theta_{\mathrm{dir}}}(\phi(u_{\mathrm{pred}}))$};
\fill[Crimson!6,rounded corners=2pt] (3.92,-5.26) rectangle (10.36,-6.26);
\node[txt] at (4.12,-5.76) {\textbf{Latent}};
\node[align=center] at (6.47,-5.76) {Predict code\\$\hat z=P(u_{\mathrm{pred}})$};
\draw[arr,draw=Crimson] (7.56,-5.76)--(8.16,-5.76);
\node[align=center] at (9.22,-5.76) {Decode\\$\hat v=D(\hat z)$};
\draw[Slate,line width=.85pt,rounded corners=2pt] (10.43,-4.43)-|(10.88,-5.08) (10.43,-5.76)-|(10.88,-5.08);
\draw[arr] (10.88,-5.08)--(11.53,-5.08);
\node[block,minimum width=3.14cm] at (13.21,-5.08) {Readout $r(\hat v,q)$};
\draw[arr] (14.85,-5.08)--(15.56,-5.08);
\node[block,fill=Crimson!9,minimum width=2.15cm] at (16.78,-5.08) {Answer $\hat y$};
\node[txt,text=Slate] at (.06,-6.58) {Each predictor receives the same requests. We compare answer accuracy and measure CPU time per forecast separately.};
\draw[Slate!35] (0,-6.96)--(17.9,-6.96);
\node[titlex] at (0,-7.43) {\textcolor{Crimson}{C}\quad Independent reuse study\qquad 1,104 states $\longrightarrow$ 4,816 questions revealed after forecasting};
\node[block] at (1.6,-8.31) {Scenario and horizon};\draw[arr] (3.32,-8.31)--(4,-8.31);
\node[block,fill=Crimson!7] at (5.99,-8.31) {Fix one latent forecast $\hat z$};\draw[arr] (7.96,-8.31)--(8.65,-8.31);
\node[block] at (10.64,-8.31) {Reveal $q\in Q_s$};\draw[arr] (12.54,-8.31)--(13.27,-8.31);
\node[block] at (15.65,-8.31) {Score $A_{\mathrm{individual}}$ and $A_{\mathrm{joint}}$};
\end{tikzpicture}}
\caption{\textbf{Three comparisons in Tool-JEPA.} (A) We vary the policy with a common fallback. (B) When fallback access can cost a slot, we record the requests that reach the predictor and vary the predictor on these fixed calls. (C) We hold each forecast fixed across questions and score both individual answers and complete sets. A request counts one question under one experimental setting.}
\label{fig:protocol-flow}\label{fig:fallback-architectures}
\end{figure*}
We distinguish the resources needed to acquire tools from those needed to make predictions. The number of tool slots limits which operations the agent can acquire before seeing the question. Once the question arrives, we assess whether the agent can predict the properties those operations leave unresolved within a given average CPU budget. We refer to each such property as a \emph{residual property}. For example, angular velocity is residual if the agent can check only for a boundary crossing, but can be read directly if the agent has acquired the appropriate state readout.
For each instance, the environment supplies a scenario $x$ comprising the observed history and any announced actions or controls. It withholds a question $q$ and its candidate answers until the agent commits to a toolset. Only the evaluator observes the reference answer $y^\ast$.
\paragraph{Acquisition.} Each trajectory or scene has a fixed initial set $\mathcal T_0$ drawn from a catalog $\mathcal C$ of transition rules, simulators, readouts and learned predictors. Each acquisition costs one of $K$ slots regardless of usage. We study two ways of providing a fallback predictor $f$. In the controlled replay, every policy has access to $f$ without using a slot. In the slot-limited fallback study, the agent must spend a slot to acquire $f$ unless $f\in\mathcal T_0$.
We define $\mathcal F_{\mathrm{CPU}}$ as the set of local predictors that use CPUs for feature extraction, fitting and inference. To evaluate the recurring cost of using a fitted predictor, we measure the CPU time spent forecasting. Let $B$ denote a prospective budget for mean forecast CPU time per incoming question. For policy $\pi$ at $K$ slots, let $\mathcal U_{\pi,K}$ index fallback calls among $N$ requests and $c_f(i)$ denote forecast CPU time on call $i$. Without reuse, for a nonempty set of calls, the mean cost is
\begin{equation}\label{eq:cpu-demand}
 \bar c_{\pi,K,f}=\tfrac{1}{N}\sum_{i\in\mathcal U_{\pi,K}}c_f(i)
 = \tfrac{|\mathcal U_{\pi,K}|}{N}\,\bar c_{f\mid\mathcal U_{\pi,K}} .
\end{equation}
The two factors are the fraction of requests that reach the predictor and the mean CPU time per forecast on those requests. When there are no calls, we set $\bar c_{\pi,K,f}=0$. We enforce the slot limit $K$ during selection and use the measured times to assess $\bar c_{\pi,K,f}\le B$ retrospectively. This budget excludes model fitting, hosted inference and tool execution. It places no deadline on an individual request.
\section{Tool Selection and Fallback Prediction}\label{sec:method}
Tool-JEPA evaluates how a policy and a predictor work together. We first record which requests each policy leaves to the predictor. Replaying those requests with alternative predictors separates changes in prediction quality from changes in the questions that reach fallback. We compare these combinations retrospectively, without using predictor costs or test outcomes to rank tools.
\subsection{Selecting Tools Before the Question Arrives}
Before seeing $q$, the agent observes $u_{\mathrm{acq}}=(x,\mathcal C,\mathcal T_0,K)$. The frequency policy ranks operations by how many development questions require them. For direct selection, a large language model (LLM) ranks tools given $u_{\mathrm{acq}}$. For selection guided by predicted questions, we ask the same LLM to propose one to three questions $\widehat Q$ about $x$ and link each requested tool to at least one question. The model produces the proposed questions, their links $\mathcal L_{\mathrm{link}}$ to tools and the ranking $\rho$ in a single response.
We write this response as $(\widehat Q,\mathcal L_{\mathrm{link}},\rho)=G_{\theta_{\mathrm{acq}}}(u_{\mathrm{acq}})$, where $\mathcal L_{\mathrm{link}}\subseteq\widehat Q\times(\mathcal C\setminus\mathcal T_0)$.
Because the model generates the ranking and proposed questions together, we evaluate the ranking $\rho$ directly. The executor validates only this list and preserves its order. Let $H$ denote the tools guaranteed in addition to $\mathcal T_0$. We set $H=\{f\}$ in the controlled replay and $H=\varnothing$ in the fallback study. The operator $\operatorname{Top}_K$ retains the first $K$ distinct eligible identifiers in order, or all if fewer remain. The effective toolset is
\begin{equation}\label{eq:acquisition-budget}
\begin{aligned}
 \mathcal E &= \mathcal C\setminus(\mathcal T_0\cup H),\quad A=\operatorname{Top}_K(\rho,\mathcal E),\\
 \mathcal T &= \mathcal T_0\cup A\cup H,\qquad |A|\le K .
\end{aligned}
\end{equation}
Algorithm~\ref{alg:anticipatory-exec} specifies the ranking and validation rules for each protocol (Figure~\ref{fig:protocol-flow}A).
\subsection{Answering the Revealed Question}
Once the agent commits to $\mathcal T$, the environment reveals $q$ and any candidate answers. The executor applies the non-fallback operations available for that question (Table~\ref{tab:domain-execution}). For example, computing angular velocity can require both advancing a simulation and reading the requested quantity. Let $e(x,q;\mathcal T)$ denote the resulting answer, or $\bot$ if the operations leave the question unresolved. Equation~\eqref{eq:agent-response} gives the agent's response after valid acquisition.
\begin{equation}\label{eq:agent-response}
\hat{y} =
\begingroup\renewcommand{\arraystretch}{0.94}\begin{cases}
e(x,q;\mathcal{T}), & e(x,q;\mathcal{T})\neq\bot,\\
 f(x,q), & e(x,q;\mathcal{T})=\bot,\ f\in\mathcal T,\\
\bot, & \text{otherwise}.
\end{cases}\endgroup
\end{equation}
The executor accepts a tool answer without consulting $y^\ast$, so even an incorrect tool answer precludes fallback. When execution reaches the second branch, we record a call before checking whether the original answerer returns a valid answer. This allows us to evaluate the CPU predictors fitted in advance on every such call, including those on which the original answerer abstains. In the third branch the agent lacks a suitable tool and a fallback predictor, so it abstains.
\begin{figure}[!htb]
\begin{contributionsbox}
\small
\refstepcounter{algorithm}
\label{alg:anticipatory-exec}
\noindent
\textcolor{Crimson}{\textbf{Algorithm~\thealgorithm.}}
\textbf{Anticipatory tool acquisition and fallback execution}
\vspace{3pt}
{\color{Crimson!45}\hrule height 0.5pt}
\vspace{4pt}
\begin{algorithmic}[1]
\setlength{\itemsep}{0pt}\setlength{\parsep}{0pt}
\Require $u_{\mathrm{acq}}=(x,\mathcal C,\mathcal T_0,K)$, policy $\pi$, protocol and fallback $f\in\mathcal C\cap\mathcal F_{\mathrm{CPU}}$
\Ensure Response $\hat y$ and execution path with fallback enabled
\Statex \textcolor{Crimson}{\textbf{Stage 1. Select tools before seeing $q$}}
\State $H\gets\{f\}$ in the replay, $\varnothing$ otherwise. Set $\mathcal E\gets\mathcal C\setminus(\mathcal T_0\cup H)$.
\If{$K=0$ or $\mathcal E=\varnothing$} $\rho\gets()$ \Comment{No acquisition request}
\ElsIf{$\pi$ ranks by development frequency}
    \State Sort $\mathcal E$ by decreasing frequency to obtain $\rho$. Break ties uniformly in the replay and by identifier otherwise.
\ElsIf{$\pi$ selects directly} request $\rho$ from the LLM given $u_{\mathrm{acq}}$
\Else\ request $(\widehat Q,\mathcal L_{\mathrm{link}},\rho)\gets G_{\theta_{\mathrm{acq}}}(u_{\mathrm{acq}})$
\EndIf
\If{the ranking is invalid in the controlled replay} $\rho\gets()$
\ElsIf{the ranking is invalid in the fallback study}
    \State Retry once. If still invalid, \Return $(\bot,\textsc{FormatError})$
\EndIf
\State $A\gets\operatorname{Top}_K(\rho,\mathcal E)$, $\mathcal T\gets\mathcal T_0\cup A\cup H$
\Statex \textcolor{Crimson}{\textbf{Stage 2. Answer using tools or fallback}}
\State Reveal $q$ and choices, then set $a \gets e(x,q;\mathcal T)$
\If{$a \neq \bot$} \Return $(a,\textsc{Tool})$
\ElsIf{$f\in\mathcal T$} \Return $(f(x,q),\textsc{Fallback})$
\Else\ \Return $(\bot,\textsc{Abstain})$
\EndIf
\end{algorithmic}
\end{contributionsbox}
\end{figure}
\subsubsection{Direct and Latent Fallback Prediction}\label{sec:fallback-prediction}
Once a request reaches fallback, the predictor must estimate an outcome $v$ from which the agent can answer the question. Both approaches use the same rule $\hat y=r(\hat v,q)$ to convert the estimate into an answer (Figure~\ref{fig:protocol-flow}B). For discrete and text questions, the input $u_{\mathrm{pred}}$ includes the observation, the question and any answer choices. The target is a vector representing the correct answer. The rule selects the admissible answer whose vector is closest to the prediction. For physical questions, the predictor receives the observed motion, controls and forecast horizon. It estimates a vector of future state coordinates from which the rule extracts the requested property. Because the question enters only at this last step, the agent can reuse the forecast for other properties at the same horizon.
For direct prediction, we fit $\hat v=g_{\theta_{\mathrm{dir}}}(\phi(u_{\mathrm{pred}}))$ to the target itself. Ridge regression, extremely randomized trees (Extra Trees) and a multilayer perceptron (MLP) let us compare linear, tree-based and neural predictors on a common feature vector $\phi(u_{\mathrm{pred}})$.
A latent predictor uses an encoder $E$ to map the training target to a code $z$. At inference, a predictor $P$ estimates the code from $u_{\mathrm{pred}}$ and a decoder $D$ recovers the target estimate. Equation~\eqref{eq:latent-prediction} separates these operations.
\begin{equation}\label{eq:latent-prediction}
z = E(v),\qquad \hat{z} = P(u_{\mathrm{pred}}),\qquad \hat{v} = D(\hat{z}).
\end{equation}
The agent has no access to $v$ at inference, but for evaluation we can also encode a known state. Comparing $D(E(v))$ with $D(P(u_{\mathrm{pred}}))$ shows how the accuracy of the same decoder changes when it receives a predicted representation in place of the encoded reference state. The two latent predictors differ in how they choose which information to retain.
\subsubsection{Learning Predictive Representations}\label{sec:predictive-representations}
\paragraph{Principal component analysis (PCA--MLP).} We standardize the target as $\tilde v=S^{-1}(v-\mu)$ using the training mean $\mu$ and diagonal matrix of training scales $S$. Let $W$ contain the principal directions of the standardized targets~\citep{jolliffe2016pca}. An MLP predicts $z=W^\top\tilde v$ from $\phi(u_{\mathrm{pred}})$. Inverse PCA gives $\widehat{\tilde v}=W\hat z$ in standardized coordinates. We return $\hat v=\mu+S\widehat{\tilde v}$ in the original units before applying the answer rule. PCA retains directions of high variance in the targets without considering how well the observations predict those directions.
\paragraph{Joint-embedding predictive architecture (JEPA).} To learn the representation together with the predictor, we adapt joint-embedding prediction~\citep{assran2023ijepa} to short sequences of numerical observations or text vectors. A shared encoder $E_{\theta_E}$ processes each of the $L$ vectors $u_t$ in $u_{\mathrm{pred}}$. Sharing its weights keeps the encoder size independent of sequence length. One hidden layer combines the ordered codes and auxiliary inputs $\mathbf c$. The target encoder maps $\tilde v$ to a training code (Equation~\eqref{eq:jepa-forecast}).
\begin{equation}\label{eq:jepa-forecast}
\begin{aligned}
\hat{z} &= P_\psi\bigl([E_{\theta_E}(u_1),\ldots,E_{\theta_E}(u_L),\mathbf c]\bigr),\\
z^\star &= E_{\bar\theta_E}(\tilde v).
\end{aligned}
\end{equation}
We want the code to preserve distinctions that matter for answering questions while remaining predictable from the observations. We therefore combine the mean squared error (MSE) of the forecast with the error of reconstructing the known target through a linear decoder $D_\omega$. Equation~\eqref{eq:jepa-objective} gives the two terms equal weight.
\begin{equation}\label{eq:jepa-objective}
\begin{aligned}
\mathcal{L}_{\mathrm{pred}} &= \operatorname{MSE}\!\bigl(\hat{z}, \operatorname{sg}(z^\star)\bigr),\\
\mathcal{L}_{\mathrm{rec}} &= \operatorname{MSE}\!\bigl(D_\omega(E_{\theta_E}(\tilde v)), \tilde v\bigr),\\
\mathcal{L}_{\mathrm{JEPA}} &= \mathcal{L}_{\mathrm{pred}} + \mathcal{L}_{\mathrm{rec}}.
\end{aligned}
\end{equation}
Here $\operatorname{sg}$ stops gradients into the target encoder. We initialize its weights $\bar\theta_E$ from the online weights $\theta_E$ and update them after each optimization step by the exponential moving average in Equation~\eqref{eq:jepa-ema}, with momentum $\tau$.
\begin{equation}\label{eq:jepa-ema}
\bar\theta_E \leftarrow \tau\bar\theta_E + (1-\tau)\theta_E.
\end{equation}
At inference, we recover $\hat v=\mu+S D_\omega(\hat z)$. We test how reliably this decoder, trained on encoded targets, recovers properties from predicted codes.
Both direct and latent predictors can refine their estimates by fitting each successive learner to the error that remains after the preceding stages~\citep{friedman2001boosting}. We combine the corrections before applying the answer rule (Appendix~\ref{sec:boosting}). A smaller numerical error may leave the selected answer unchanged, so we measure the gain in correct answers alongside the extra CPU time.
\subsection{Answer Reliability and Fallback Workload}\label{sec:evaluation-measures}
Consider $N$ question--setting pairs. Let $N_{\rm tool}$ count correct answers supplied before fallback and let $\mathcal U$ index the fallback calls under the conditions being compared. If $C_i(f)$ indicates a correct answer by $f$ on call $i$, the agent's accuracy is
\begin{equation}\label{eq:system}
 A_{\mathrm{system}}(f)=\tfrac{N_{\rm tool}}{N}+\tfrac{1}{N}\sum_{i\in\mathcal U}C_i(f).
\end{equation}
In Equation~\eqref{eq:system}, the first term gives the share of all requests answered correctly by tools and the second gives the share answered correctly by the predictor. Replacing the predictor affects only the second term, whereas changing the tool selection policy can alter both. Because the denominator includes every request, an incorrect answer and an abstention receive the same score even when their consequences differ.
\textbf{Coverage and reliability.} Let $N_{\rm ret}$ count returned answers and $N_{\rm ok}$ count correct answers. Coverage is $N_{\rm ret}/N$. Treating each question and its complete reference answer as one required item, we compute
\begin{equation}\label{eq:reliability}
 P_{\rm ans}=\tfrac{N_{\rm ok}}{N_{\rm ret}},\quad R=\tfrac{N_{\rm ok}}{N},\quad F_1=\tfrac{2N_{\rm ok}}{N+N_{\rm ret}}.
\end{equation}
Precision $P_{\rm ans}$ is the fraction of returned answers that are correct, so $1-P_{\rm ans}$ is the error rate among answers an operator can act on. Both require at least one returned answer. Recall $R$ measures the fraction of all requests answered correctly and thus equals system accuracy. In the micro $F_1$ score, a wrong answer counts both as an incorrect response and as a missed reference answer. An abstention or a terminal formatting failure counts only as a missed reference answer. To compare predictors $f$ and $g$ on the same nonempty set of calls $\mathcal U$, let $N_{\mathrm{fixed}}$ count errors that $g$ corrects relative to $f$ and $N_{\mathrm{lost}}$ count correct answers that $g$ loses. Equation~\eqref{eq:paired-improvement} gives the accuracy change in percentage points on calls. Multiplying by the fraction $|\mathcal U|/N$ gives the change for the full agent.
\begin{equation}\label{eq:paired-improvement}
\Delta_{\mathrm{pred}}(g,f) = 100\tfrac{N_{\mathrm{fixed}} - N_{\mathrm{lost}}}{|\mathcal{U}|}.
\end{equation}
We require an exact choice, equality of selected sets, or an exact normalized string for short answers. Numerical answers must have the correct dimensions and satisfy Equation~\eqref{eq:numerical-tolerance},
\begin{equation}\label{eq:numerical-tolerance}
\|\hat{y} - y^\ast\|_\infty \le \epsilon_{\mathrm{abs}} + \epsilon_{\mathrm{rel}}\|y^\ast\|_\infty,
\end{equation}
for environment-specified tolerances $\epsilon_{\mathrm{abs}}$ and $\epsilon_{\mathrm{rel}}$.
If a decision requires several answers, a correct answer to one question cannot compensate for an error on another. For each state $s$ in a collection $\mathcal S$, we fix one forecast before revealing the questions $Q_s$ (Figure~\ref{fig:protocol-flow}C). Let $C_{s,q}$ indicate a correct answer. Individual accuracy gives each question equal weight, whereas joint accuracy counts a state as correct only if all its answers are correct.
\begin{equation}\label{eq:joint-accuracy}
\begin{aligned}
A_{\mathrm{individual}} &= \tfrac{\sum_{s\in\mathcal{S}} \sum_{q\in Q_s} C_{s,q}}{\sum_{s\in\mathcal{S}} |Q_s|},\\
A_{\mathrm{joint}} &= \tfrac{1}{|\mathcal{S}|} \sum_{s\in\mathcal{S}} \prod_{q\in Q_s} C_{s,q}.
\end{aligned}
\end{equation}
We compute both quantities in Equation~\eqref{eq:joint-accuracy} first from encoded reference states and then from predicted codes, keeping the decoder and scoring rules fixed.
\section{Experimental Design}\label{sec:experiments}
The three comparisons in Figure~\ref{fig:protocol-flow} use different units of analysis. For RQ1, we compare policies on all incoming requests, first guaranteeing access to the same predictor and then allowing the predictor to occupy a tool slot. For RQ2, we compare predictors on the calls recorded in the second protocol. We assess the completeness of a shared forecast separately, using each future state as the unit of analysis.
\subsection{CPU Profiling}\label{sec:experimental-setting}
We measure answer quality and CPU time separately. The original evaluations used CPU-only GitHub Codespaces for local fitting and inference. To compare costs on a common host, we refit eleven predictor designs on an Intel Core i7-8700 running Windows with one numerical thread per worker. We measure the median CPU time per forecast separately for Plancraft, ScienceWorld, CLEVRER and each of the two SimPhysQA systems. To estimate mean demand per request in Equation~\eqref{eq:cpu-demand}, we multiply each median by the corresponding number of recorded calls, sum over workloads and divide by the total number of requests. Because the reconstructed workloads do not reproduce every original prediction, we use the refits only for timing and retain the archived accuracy scores (Appendix~\ref{app:cpu}).
\subsection{Controlled Replay with Guaranteed Fallback}\label{sec:selection-replay}
We apply the recorded tool rankings from the first LLM responses for 990 questions, three LLMs, two acquisition prompt conditions and $K\in\{1,2,3,4,6,10\}$. Because instructions given only to the answerer leave the ranking unchanged, we count each such pair once. This yields 35,640 matched cases per policy under the original prompts and tool menus. We guarantee access at execution, so the prompts do not tell the models that fallback will be free. At execution, every policy can use four-stage JEPA without spending a slot whenever the other tools leave a question unanswered. For frequency-based selection, we compute the expected accuracy under uniform tie-breaking by averaging over all equally likely subsets at the cutoff.
Both LLM policies must return a ranked list of tool identifiers as strings in a JSON object. We allow enclosing code fences and validate only the list, leaving the proposed questions and their links unscored. If validation fails, the agent acquires no additional tools and receives no retry. Otherwise, we remove duplicate and ineligible identifiers, including the guaranteed predictor, before applying the slot limit. The agent accepts any answer supplied by the tools, even if it is incorrect.
To test how the usefulness of historical frequency depends on the questions asked, we define an operation as uncommon if it occurs in fewer than 20\% of development questions for its catalog. Under the benchmark rules, 287 of the 990 questions require at least one such operation. Within each dataset, we reweight the two groups to give such questions 0, 25, 50, 75 or 100\% of the weight, preserving each dataset's share of the total (Appendix~\ref{app:mix}). Holding selections and answers fixed isolates the effect of changing the mix of questions. We recompute the weighted differences in 10,000 paired bootstrap samples of the 574 source groups (trajectories or scenes), resampling within datasets to obtain 95\% percentile intervals.
\subsection{Slot-Limited Fallback Access}
In the fallback study, the agent can acquire $K\in\{0,1,2,3,4,6,10\}$ additional tools. The frequency policy fills as many slots as possible and breaks ties by operation identifier. We request a new selection from the LLM at each positive budget. At $K=0$ the agent uses only $\mathcal T_0$. At $K=10$, every eligible operation fits, but the LLM can omit operations that it selected at a smaller budget.
We evaluate frequency-based and direct LLM selection across three language models, four prompt conditions and seven budgets (Appendix~\ref{app:protocol}). Each of the 990 questions appears in 168 settings, so the unit of analysis for CPU demand is a question in a particular setting. Of 166,320 question--setting pairs, 100,296 reach the fallback predictor. The fraction ranges from 20.44\% in SimPhysQA to 70.39\% in CLEVRER (Table~\ref{tab:exp-reach}). Repeated calls on a question contribute to CPU demand but do not constitute independent observations. The archived fallback-off condition also suppresses nearest-transition retrieval in ScienceWorld (Appendix~\ref{app:off}).
\label{sec:predictor-configurations}
We evaluate 17 alternatives for answering the recorded requests. Eleven share the same inputs, targets, answer rules and data splits within each domain. The primary comparison pairs three direct predictors with two latent predictors, each fitted in a single stage. We then evaluate their four-stage variants and a mixed ensemble. The six remaining answerers differ in their inputs or targets. They include the original executor, which uses a hosted language model with tool evidence for discrete and text-based questions and an Extra Trees regressor on SimPhysQA, and five predictors with the original features and targets (Appendix~\ref{app:models}).
\paragraph{Input and target representations.} We initially encode each text field with 64 signed hash features and use physical measurements and controls directly on SimPhysQA. To test whether the findings depend on this choice, we repeat all eleven matched comparisons with a frozen, quantized MiniLM encoder~\citep{minilmqa} for text. On CLEVRER we also add motion measurements from the observed frames. We retain the original physical predictions. Replacing the text encoder changes both the inputs and the distances between candidate answers. We therefore estimate the effect of the full change and evaluate motion separately.
\subsection{Reusing One Forecast Across Questions}\label{sec:controlled-representations}
A direct physical predictor can also supply multiple answers from one state. We restrict this study to latent predictors to examine which properties survive prediction and decoding when the agent commits to one representation before seeing the questions. We compare PCA--MLP and JEPA on 4,816 questions about 1,104 future states (Table~\ref{tab:controlled-cohort}). For Plancraft we fit on NeSyS development transitions and predict 704 successor inventories from 95 trajectories in the Plancraft training split. Given the action type, quantity, source and destination, the model must support questions about the item and count in both affected slots. For each physical system we generate 75 fitting and 100 evaluation trajectories with seed 20261205. Each contributes states at one and two seconds under the scheduled intervention. We ask six questions about each arm state and four about each load state. The four load questions concern position, swing angle, angular velocity and boundary status.
We use eight latent coordinates per model in the primary comparison, with target dimensions of 8 for the arm, 12 for the load and 506 for the inventory. We match training examples, epochs and batch sizes. Each predictor has its own decoder, namely inverse PCA for PCA--MLP and the learned linear reconstruction layer for JEPA. To compare them under a common decoding procedure, we also fit a separate ridge regression for each predictor from standardized training codes to known states, with penalty one. Decoding an encoded reference state tests which properties the representation and decoder can preserve. Substituting the predicted code tests whether those properties remain recoverable after forecasting. We repeat the comparison without standardizing codes and vary the encoder, width and reconstruction weight (Appendix~\ref{app:cpu}).
To quantify uncertainty in the fallback and reuse studies, we estimate 95\% percentile intervals from 5,000 paired bootstrap samples of source groups within domains. Each draw retains all questions, horizons and settings from a sampled trajectory or scene. The intervals describe variation across source groups for fixed model fits. We interpret the family of boosting comparisons as exploratory.
\section{RQ1. Tool Selection, Reliability and CPU Demand}\label{sec:results}\label{sec:results-rq1}
When every policy can use the same fallback predictor, differences in accuracy reflect which requests the tools resolve and which they pass to the predictor. When the predictor itself can occupy a slot, selection also determines whether the agent can respond. We therefore examine both the fraction of requests answered and the reliability of those answers.
\subsection{Selection Across Question Distributions}
In the controlled replay, every request receives an answer, so precision, recall and micro $F_1$ equal system accuracy. Frequency-based selection achieves 44.18\% accuracy on the observed question mix, compared with 42.88\% for selection guided by predicted questions and 42.45\% for direct LLM selection (Table~\ref{tab:selection-replay}). The respective advantages are 1.30 percentage points (pp) and 1.73 pp, with paired 95\% intervals of $[0.83,1.79]$ and $[1.15,2.34]$ (Table~\ref{tab:paired-main}). The predictor handles 79.43\%, 84.50\% and 85.17\% of requests, respectively.
\begin{table}[!htb]
\centering\small\setlength{\aboverulesep}{1.5pt}\setlength{\belowrulesep}{1.5pt}
\caption{\textbf{System accuracy (\%) on the observed question mix.} All three policies have the same fallback. Direct LLM and Predicted denote tool selection without and with predicted questions, respectively. The pooled row weights questions equally.}\label{tab:selection-replay}
\begin{tabular*}{\linewidth}{@{\extracolsep{\fill}}lrrr@{}}\toprule
Dataset & Frequency & Direct LLM & Predicted\\\midrule
Plancraft & 43.53 & 43.11 & 43.36\\
ScienceWorld & 63.75 & 63.43 & 63.43\\
CLEVRER & 21.00 & 21.00 & 21.00\\
SimPhysQA & 55.83 & 41.39 & 44.39\\\midrule
Pooled & 44.18 & 42.45 & 42.88\\\bottomrule
\end{tabular*}
\end{table}
\begin{figure}[!htb]
\centering
\begin{tikzpicture}[x=.0078\linewidth,y=.86cm,font=\small]
\node[anchor=west] at (-9,.94) {Accuracy relative to frequency (percentage points)};
\draw[Crimson,thick] (0,.52)--(10,.52) node[right,black] {Predicted questions};
\fill[Crimson] (5,.52) circle (2pt);
\draw[Slate,thick,dashed] (62,.52)--(72,.52) node[right,black] {Direct LLM};
\fill[Slate] (67,.52) ++(-2pt,-2pt) rectangle ++(4pt,4pt);
\foreach \v in {-2,-1.5,-1,-0.5,0}{\draw[Slate!22] (0,\v)--(100,\v);\node[left] at (0,\v) {$\v$};}
\draw[Slate!85] (0,0)--(100,0);
\foreach \i in {0,25,50,75,100}{\node[below] at (\i,-2.28) {\i};}
\draw[Crimson,thick] plot[mark=*,mark size=1.9pt] coordinates {(0,-1.65135)(25,-1.23048)(50,-.80961)(75,-.38874)(100,.03213)};
\draw[Slate,thick,dashed] plot coordinates {(0,-2.13505)(25,-1.64473)(50,-1.15441)(75,-.66409)(100,-.17378)};
\foreach \i/\v in {0/-2.13505,25/-1.64473,50/-1.15441,75/-.66409,100/-.17378}{\fill[Slate] (\i,\v) ++(-1.8pt,-1.8pt) rectangle ++(3.6pt,3.6pt);}
\node at (50,-2.98) {Questions requiring uncommon operations (\%)};
\end{tikzpicture}
\caption{\textbf{Changing the question mix.} Differences from frequency-based selection average over six budgets, three LLMs and two prompt conditions with four-stage JEPA always available. Both gaps narrow as absolute accuracy falls for all three policies.}\label{fig:selection-shift}
\end{figure}
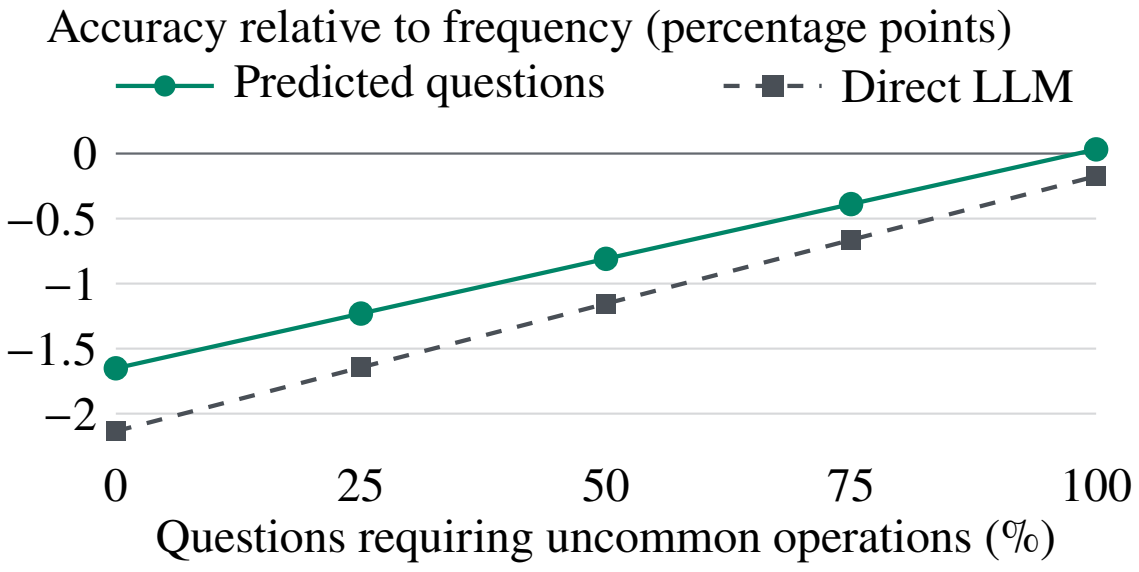
\paragraph{Why the policies differ across environments.} SimPhysQA supplies 100 of 990 questions but accounts for 88.6\% of the pooled lead over predicted questions and 84.3\% of the lead over direct selection. To answer a SimPhysQA question with tools alone, the agent needs both the operations that simulate motion and the operation that reads out the requested property. Frequency-based selection supplies the full set on 89.58\% of cases, compared with 46.36\% for selection guided by predicted questions and 40.11\% for direct selection. On CLEVRER, none of the selected operations supplies a complete answer under the replay rules. Every policy therefore uses the same fallback on every request. When we exclude SimPhysQA and pool the remaining 890 questions, the two leads shrink to 0.17 and 0.30 pp.
\paragraph{Changing the question mix.} All three policies answer fewer questions correctly as uncommon operations become more prevalent, but accuracy declines fastest under frequency-based selection. As the share of questions requiring uncommon operations rises from zero to 100\%, the accuracy difference between selection guided by predicted questions and frequency-based selection shifts from $-1.65$ to $+0.03$ pp. The corresponding change is $+1.68$ pp (95\% interval $[1.06,2.32]$) for predicted questions and $+1.96$ pp $[1.20,2.76]$ for direct LLM selection (Figure~\ref{fig:selection-shift}). The difference between these changes is $-0.28$ pp $[-0.63,0.09]$. The interval includes zero, so the narrowing gap offers little evidence of an additional benefit from asking the model to predict questions. When every question requires an uncommon operation and $K=1$, predicted questions yield 31.02\% accuracy, direct LLM selection 30.77\% and frequency 30.18\%. Most of the advantage comes from two smelting questions and one question about the tip of the robotic arm.
A ranking may identify useful tools even when the model includes explanatory text that violates the requested format. On the observed mix, accepting a single unambiguous JSON object surrounded by prose changes the difference between predicted questions and direct LLM selection from $+0.43$ to $-0.05$ pp $[-0.16,0.06]$. How the executor handles formatting errors therefore affects the comparison between these policies.
\subsection{Coverage and Errors with Slot-Limited Access}\label{sec:coverage}
When fallback access can cost a slot, a policy can improve accuracy by answering more requests even if a smaller fraction of its answers are correct. We compare the two policies on the same 83,160 cases. With four-stage JEPA, direct LLM selection returns 11,032 correct tool answers and 13,918 correct predictions on 38,292 calls. Frequency-based selection returns 12,528 correct tool answers and 21,804 correct predictions on 62,004 calls. By Equation~\eqref{eq:system}, frequency-based selection gains 9,382 correct answers, of which 7,886 come from the predictor. Its greater coverage yields higher system accuracy (41.28\% versus 30.00\%), even though direct LLM selection gives higher precision among returned answers (48.25\% versus 44.23\%, Table~\ref{tab:res-policy}).\par
\begin{table}[!htb]
\centering\small\setlength{\aboverulesep}{1.5pt}\setlength{\belowrulesep}{1.5pt}
\caption{\textbf{Answer reliability over 83,160 requests per policy (\%).} The on condition permits four-stage JEPA when available. The off condition suppresses predictor answers and nearest-transition retrieval in ScienceWorld. Recall equals system accuracy.}\label{tab:reliability}
\setlength{\tabcolsep}{2pt}
\begin{tabular*}{\linewidth}{@{\extracolsep{\fill}}llrrrr@{}}\toprule
Policy & Fallback & Coverage & Precision & Recall & $F_1$\\\midrule
Direct LLM & Off & 15.32 & 82.78 & 12.68 & 21.99\\
Frequency & Off & 17.84 & 80.42 & 14.34 & 24.34\\\midrule
Direct LLM & On & 62.18 & 48.25 & 30.00 & 37.00\\
Frequency & On & 93.35 & 44.23 & 41.28 & 42.70\\\bottomrule
\end{tabular*}\end{table}
To explain the difference between precision and recall, we examine which requests each policy answers. Frequency-based selection raises coverage by 31.17 pp (95\% interval $[28.91,33.41]$) and recall by 11.28 pp $[9.87,12.71]$ relative to direct LLM selection. The precision difference is $-4.03$ pp $[-5.69,-2.40]$, while micro $F_1$ rises by 5.70 pp $[4.38,7.03]$ (Table~\ref{tab:reliability}). Among requests that direct selection leaves unanswered or loses to format errors, frequency returns 9,328 correct and 16,658 wrong answers. On requests that both policies answer, frequency corrects 248 errors and introduces 152. The aggregate gain thus arises mainly from answering requests on which direct selection returns nothing.
The coverage advantage persists when we restrict the comparison to the two GPT models, which rarely return invalid rankings. More slots alone do not guarantee greater coverage because the LLM selects tools afresh at each budget. As direct selection leaves more requests unanswered, accuracy pooled across policies falls from 40.24\% at $K=6$ to 38.80\% at $K=10$ (Appendix~\ref{app:off}).
\subsection{How Selection Changes CPU Demand}
We estimate the forecast computation associated with these additional answers separately from the cost of selecting and running tools. With four-stage JEPA, frequency-based selection invokes the predictor on 74.56\% of incoming requests and direct LLM selection on 46.05\%. Weighting the same CPU profiles by these policies' respective workloads gives an estimated 157.4 versus 97.9 $\mu\mathrm{s}$ of forecast CPU time per incoming request, including requests that require no prediction. In the controlled replay, frequency-based selection invokes the predictor less often than direct LLM selection. The protocols also differ in validation, budgets and tie-breaking, so we cannot attribute the reversal to guaranteed access alone.
Tool selection also changes the mix of requests on which we evaluate each predictor. All 17 answerers achieve higher accuracy on the calls recorded under direct LLM selection when each call receives equal weight. Giving each domain equal weight reverses 11 of these comparisons (Table~\ref{tab:res-matrix}). For four-stage JEPA, differences in the proportion of calls from each domain account for 0.815 pp of the 1.18 pp gap (Appendix~\ref{app:composition}).
\begin{table*}[!htb]
\centering
\small
\caption{\textbf{Fallback accuracy across all 17 answerer configurations and sensitivity to tool acquisition.} Domain columns report accuracy on identical recorded fallback calls within each environment. Calls and Domains give equal weight to individual calls and individual environments, respectively. The final two columns report the difference between direct LLM selection and frequency-based selection in percentage points (pp). Negative values favor frequency-based acquisition. Bold denotes the highest accuracy in each accuracy column. Differences are computed before rounding.}
\label{tab:res-matrix}
\setlength{\tabcolsep}{2.4pt}\renewcommand{\arraystretch}{1.00}\setlength{\aboverulesep}{1.3pt}\setlength{\belowrulesep}{1.3pt}
\begin{tabular*}{\linewidth}{@{\extracolsep{\fill}}llrrrrrrrr@{}}
\toprule
& &
\multicolumn{4}{c}{Domain accuracy (\%)} &
\multicolumn{2}{c}{Overall accuracy (\%)} &
\multicolumn{2}{c}{Policy gap (pp)} \\
\cmidrule(lr){3-6}
\cmidrule(lr){7-8}
\cmidrule(l){9-10}
Design & Answerer &
Plancraft & ScienceWorld & CLEVRER & SimPhysQA &
Calls & Domains & Calls & Domains \\
\midrule
Reference
& Original executor
& 37.67 & 38.42 & \textbf{47.53} & 43.39
& \textbf{40.35} & \textbf{41.75}
& $+1.57$ & $+1.09$ \\
\midrule
Original pipelines
& Extra Trees
& 34.97 & 52.79 & 25.27 & 43.39
& 36.79 & 39.11 & $+2.47$ & $+1.07$ \\
& Ridge
& 38.28 & 58.19 & 5.79 & 33.08
& 34.70 & 33.83 & $+2.64$ & $+0.69$ \\
& MLP
& \textbf{39.75} & 60.00 & 13.99 & 37.86
& 37.95 & 37.90 & $+3.13$ & $-0.13$ \\
& PCA--MLP
& 30.09 & 62.96 & 24.95 & 39.02
& 36.22 & 39.26 & $+1.45$ & $-0.77$ \\
& JEPA
& 32.65 & 58.93 & 17.33 & 27.49
& 34.49 & 34.10 & $+0.35$ & $-0.76$ \\
\midrule
Matched, one stage
& Extra Trees
& 26.85 & 65.33 & 28.95 & 34.83
& 35.86 & 38.99 & $+1.55$ & $+0.24$ \\
& Ridge
& 22.33 & 68.87 & 22.10 & 29.82
& 32.49 & 35.78 & $+1.51$ & $+0.15$ \\
& MLP
& 31.74 & 62.35 & 26.61 & 33.37
& 37.14 & 38.52 & $+0.55$ & $-1.14$ \\
& PCA--MLP
& 30.58 & 59.29 & 23.63 & \textbf{48.98}
& 35.72 & 40.62 & $+1.70$ & $-0.98$ \\
& JEPA
& 28.67 & 60.30 & 18.53 & 33.02
& 33.20 & 35.13 & $+1.38$ & $-0.56$ \\
\midrule
Matched, four stages
& Extra Trees
& 27.18 & 64.45 & 29.27 & 36.40
& 35.96 & 39.32 & $+1.27$ & $-0.05$ \\
& Ridge
& 21.69 & 68.87 & 22.14 & 29.82
& 32.17 & 35.63 & $+1.64$ & $+0.23$ \\
& MLP
& 27.70 & 64.25 & 28.06 & 33.02
& 35.79 & 38.26 & $+1.63$ & $-0.61$ \\
& PCA--MLP
& 27.63 & 60.53 & 25.99 & 46.36
& 34.92 & 40.13 & $+1.40$ & $-1.33$ \\
& JEPA
& 31.42 & 61.98 & 21.24 & 33.14
& 35.62 & 36.94 & $+1.18$ & $-0.79$ \\
& Mixed
& 21.37 & \textbf{70.35} & 28.30 & 36.40
& 34.00 & 39.11 & $+1.61$ & $-0.47$ \\
\bottomrule
\end{tabular*}
\end{table*}
\section{RQ2. Cost and Reliability of Fallback Prediction}\label{sec:results-rq2}
Because each policy leaves a different set of requests unresolved, a comparison across policies cannot tell us which predictor handles the same requests more reliably. We therefore evaluate each matched predictor on all 100,296 recorded calls and weight its measured CPU times by the same workload.
\subsection{CPU Cost per Forecast and Accuracy}
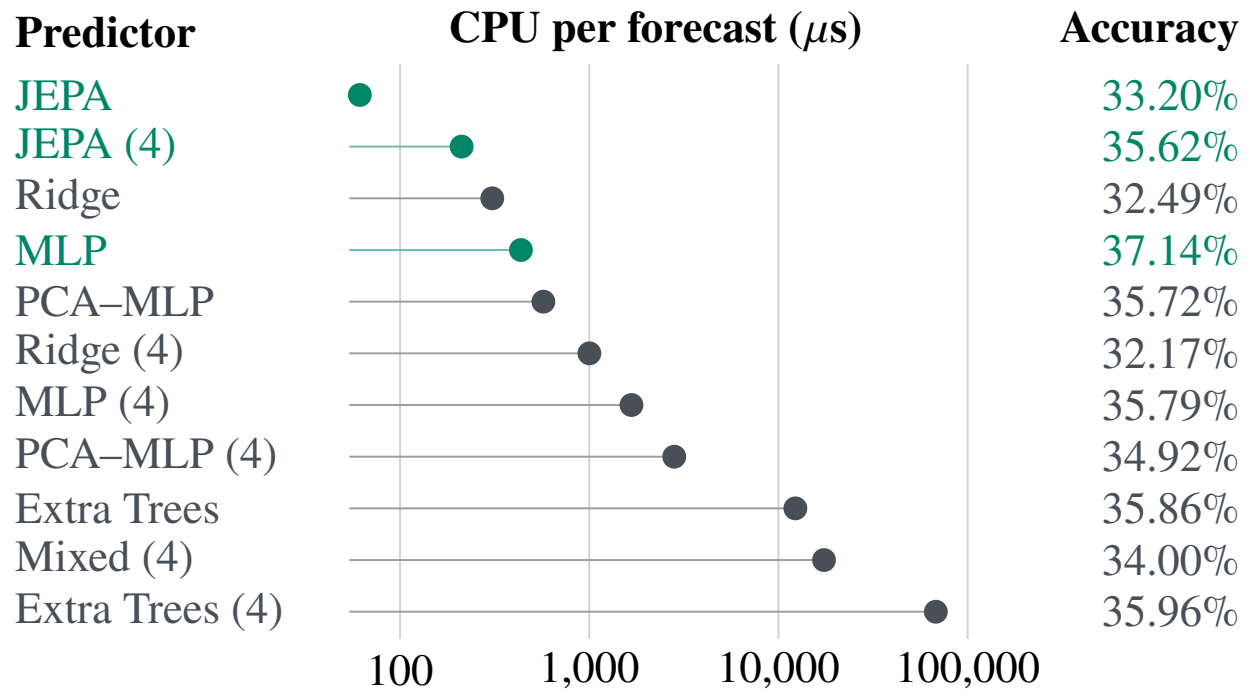
\begin{figure}[!htb]
\centering
\resizebox{\linewidth}{!}{\begin{tikzpicture}[x=1cm,y=.915cm,font=\small]
\node[anchor=west] at (0,0) {\textbf{Predictor}};
\node at (4.66,0) {\textbf{CPU per forecast ($\mu$s)}};
\node[anchor=east] at (8.92,0) {\textbf{Accuracy}};
\foreach \x/\lab in {2.85/100,4.19/{1,000},5.53/{10,000},6.87/{100,000}}{
\draw[Slate!25] (\x,-.25)--(\x,-4.7);
\node[font=\small] at (\x,-4.94) {\lab};}
\node[anchor=west,text=Crimson] at (0,-0.49) {JEPA};\draw[Crimson!55] (2.49,-0.49)--(2.565,-0.49);\fill[Crimson] (2.565,-0.49) circle (2.4pt);\node[anchor=east,text=Crimson] at (8.92,-0.49) {33.20\%};
\node[anchor=west,text=Crimson] at (0,-0.89) {JEPA (4)};\draw[Crimson!55] (2.49,-0.89)--(3.286,-0.89);\fill[Crimson] (3.286,-0.89) circle (2.4pt);\node[anchor=east,text=Crimson] at (8.92,-0.89) {35.62\%};
\node[anchor=west,text=Slate] at (0,-1.29) {Ridge};\draw[Slate!55] (2.49,-1.29)--(3.503,-1.29);\fill[Slate] (3.503,-1.29) circle (2.4pt);\node[anchor=east,text=Slate] at (8.92,-1.29) {32.49\%};
\node[anchor=west,text=Crimson] at (0,-1.69) {MLP};\draw[Crimson!55] (2.49,-1.69)--(3.706,-1.69);\fill[Crimson] (3.706,-1.69) circle (2.4pt);\node[anchor=east,text=Crimson] at (8.92,-1.69) {37.14\%};
\node[anchor=west,text=Slate] at (0,-2.09) {PCA--MLP};\draw[Slate!55] (2.49,-2.09)--(3.865,-2.09);\fill[Slate] (3.865,-2.09) circle (2.4pt);\node[anchor=east,text=Slate] at (8.92,-2.09) {35.72\%};
\node[anchor=west,text=Slate] at (0,-2.49) {Ridge (4)};\draw[Slate!55] (2.49,-2.49)--(4.191,-2.49);\fill[Slate] (4.191,-2.49) circle (2.4pt);\node[anchor=east,text=Slate] at (8.92,-2.49) {32.17\%};
\node[anchor=west,text=Slate] at (0,-2.89) {MLP (4)};\draw[Slate!55] (2.49,-2.89)--(4.489,-2.89);\fill[Slate] (4.489,-2.89) circle (2.4pt);\node[anchor=east,text=Slate] at (8.92,-2.89) {35.79\%};
\node[anchor=west,text=Slate] at (0,-3.29) {PCA--MLP (4)};\draw[Slate!55] (2.49,-3.29)--(4.792,-3.29);\fill[Slate] (4.792,-3.29) circle (2.4pt);\node[anchor=east,text=Slate] at (8.92,-3.29) {34.92\%};
\node[anchor=west,text=Slate] at (0,-3.69) {Extra Trees};\draw[Slate!55] (2.49,-3.69)--(5.650,-3.69);\fill[Slate] (5.650,-3.69) circle (2.4pt);\node[anchor=east,text=Slate] at (8.92,-3.69) {35.86\%};
\node[anchor=west,text=Slate] at (0,-4.09) {Mixed (4)};\draw[Slate!55] (2.49,-4.09)--(5.853,-4.09);\fill[Slate] (5.853,-4.09) circle (2.4pt);\node[anchor=east,text=Slate] at (8.92,-4.09) {34.00\%};
\node[anchor=west,text=Slate] at (0,-4.49) {Extra Trees (4)};\draw[Slate!55] (2.49,-4.49)--(6.645,-4.49);\fill[Slate] (6.645,-4.49) circle (2.4pt);\node[anchor=east,text=Slate] at (8.92,-4.49) {35.96\%};
\end{tikzpicture}}
\caption{\textbf{Forecast cost and fallback accuracy.} Dots show CPU time on a logarithmic scale, weighted by the 100,296 archived calls. Accuracy comes from the original predictions. Four-stage fits carry the suffix (4). The highlighted predictors each achieve higher pooled accuracy than every faster design at the measured costs.}\label{fig:cpu-accuracy}
\end{figure}

Among the eleven matched designs, single-stage JEPA uses the least CPU time per forecast ($61.3\,\mu\mathrm{s}$) and answers 33.20\% of archived calls correctly. Four-stage JEPA reaches 35.62\% at $211.7\,\mu\mathrm{s}$. The single-stage multilayer perceptron (MLP) leads on pooled accuracy at 37.14\% and uses $435.4\,\mu\mathrm{s}$ per forecast (Figure~\ref{fig:cpu-accuracy}). Ridge requires the least CPU time to fit (Table~\ref{tab:cpu-matched}). The cost of fitting a model once and the cost of using it repeatedly thus favor different predictors. Forecast times include implementation overhead.
\subsection{Direct and Latent Predictors by Question Type}
The pooled result gives the most weight to domains with the most fallback calls. Among the five matched single-stage predictors, a direct predictor achieves the highest accuracy in each domain with discrete or text-based answers (Table~\ref{tab:res-matrix}). The MLP answers 31.74\% of Plancraft calls correctly, ridge regression 68.87\% of ScienceWorld calls, and Extra Trees 28.95\% of CLEVRER calls. On SimPhysQA, where the target is a vector of physical quantities, PCA--MLP achieves 48.98\% accuracy. This exceeds Extra Trees, the strongest direct predictor, by 14.15 pp (95\% interval $[3.60,25.71]$ across 40 trajectories). The advantage is specific to PCA--MLP, since JEPA achieves 33.02\% compared with 34.83\% for Extra Trees. In the reconstructed SimPhysQA workload, PCA--MLP uses $678.8\,\mu\mathrm{s}$ per forecast compared with $14{,}710.7\,\mu\mathrm{s}$ for Extra Trees. Its accuracy advantage therefore coincides with lower measured cost. Among the other three datasets, only the ScienceWorld interval for the leading direct predictor versus the leading latent predictor excludes zero (Table~\ref{tab:paired-main}). Appendix~\ref{app:cpu} reports sensitivity to pretrained features and observed motion.
\subsection{Returns from Additional Prediction Stages}\label{sec:corrections}
Additional stages change which predictor leads on Plancraft. Four stages of JEPA correct 1,994 Plancraft errors and introduce 572 relative to the first stage. By Equation~\eqref{eq:paired-improvement} the gain is 2.75 pp ($[0.64,5.02]$). The direct MLP loses 4.04 pp ($[-7.23,-0.80]$). The MLP's initial advantage of 3.07 pp becomes a 3.72 pp advantage for JEPA. JEPA gains 1.68 pp on ScienceWorld, 2.71 pp on CLEVRER and 0.12 pp on SimPhysQA. The intervals for these three gains include zero (Table~\ref{tab:res-boost}). With pretrained text and motion the CLEVRER gain reaches 5.74 pp ($[0.72,10.77]$).
Across domains, the additional JEPA stages yield 2,428 more correct answers, a gain of 2.42 pp on calls. Because these calls account for only 100,296 of 166,320 requests, the gain in system accuracy is 1.46 pp. Selecting learners by held-out squared error improves on four-stage JEPA in ScienceWorld and CLEVRER but reduces accuracy on Plancraft (Appendix~\ref{app:corrections}).
\subsection{Reuse and the Accuracy of Decoded Properties}\label{sec:decoder}
Several questions can refer to the same physical state. Grouping the 3,434 SimPhysQA calls by trajectory and horizon within each policy, acquisition model, prompt and slot budget leaves 1,934 distinct forecasts. Perfect reuse could avoid 1,500 forecasts, or 43.68\% of physical calls and 1.50\% of all fallback calls. These counts exclude cache overhead and do not measure elapsed time. We next use the independent study of 1,104 states to examine whether a shared forecast answers every associated question correctly.
Changing the decoder alone reverses which latent predictor answers more questions correctly about the tethered load. We keep each model's forecasts fixed and change how we recover physical quantities from them. Across 200 states, the original decoders yield 289 correct answers for PCA--MLP and 212 for JEPA out of 800 (Table~\ref{tab:res-state}). With ridge regression on standardized codes, PCA--MLP loses 138 correct answers on balance and JEPA gains 61. JEPA then leads by 15.25 pp ($[11.62,19.00]$).
The result depends on scaling because ridge regression penalizes large decoder coefficients. Changing the scale of an input changes the coefficient needed to recover the same physical quantity. Fitting ridge regression without standardizing the codes changes the JEPA minus PCA--MLP difference to $-5.375$ pp ($[-8.625,-2.125]$, Table~\ref{tab:scaling}). PCA--MLP answers 28 more position questions, 71 more swing-angle questions and 65 more boundary questions correctly. Its total for angular velocity remains unchanged. JEPA loses one answer on balance. These changes occur with every forecast held fixed. Appendix~\ref{app:diagnostics} derives this dependence and gives the counts for each property.
\begin{table}[!htb]
\centering\small\setlength{\aboverulesep}{1.5pt}\setlength{\belowrulesep}{1.5pt}
\caption{\textbf{One set of forecasts, three decoding rules.} Each row scores the same 800 tethered-load questions. The gap is JEPA minus PCA--MLP in percentage points, calculated before rounding. Appendix~\ref{app:cpu} reports paired intervals.}\label{tab:scaling}
\setlength{\tabcolsep}{2pt}\begin{tabular*}{\linewidth}{@{\extracolsep{\fill}}lrrr@{}}\toprule
Decoder & PCA--MLP (\%) & JEPA (\%) & Gap\\\midrule
Native & 36.12 & 26.50 & $-9.63$\\
Standardized ridge & 18.88 & 34.12 & $+15.25$\\
Unscaled ridge & 39.38 & 34.00 & $-5.38$\\\bottomrule
\end{tabular*}\end{table}
Both inverse PCA and standardized ridge recover all 800 answers when given the codes of the true load states. Their accuracy differs when they receive predicted codes, so success in reconstructing a known state does not establish how well a decoder will handle forecast errors (Appendix~\ref{app:recovery}).

\subsection{Reliability Across Related Questions}\label{sec:joint}
For a decision that requires several answers, the distribution of errors across states matters. With eight latent coordinates and standardized ridge decoding, neither latent predictor answers all questions correctly for any of the 704 inventories or 200 arm states (Table~\ref{tab:res-state}). For the tethered load, JEPA answers 273 of 800 questions correctly, compared with 151 for PCA--MLP. Although JEPA returns 122 more correct answers overall, PCA--MLP is more accurate on angular velocity, the property requested in Figure~\ref{fig:intro_figure}. Only nine JEPA forecasts meet the angular velocity tolerance, compared with 33 for PCA--MLP. JEPA's gains of 16 correct positions, 61 swing angles and 69 boundary decisions outweigh these 24 losses when each property receives equal weight (Table~\ref{tab:load-property}).
The nine JEPA forecasts that meet the angular velocity tolerance are the only ones that can satisfy all four requirements. Of these, just two also answer the other three questions correctly. The remaining 265 correct answers come from forecasts with at least one error. No PCA--MLP forecast meets the position or swing angle tolerance. The difference in joint accuracy is 1.00 pp ($[0.00,2.50]$). To assess whether errors tend to coincide, we compare the observed joint rate with the rate expected if correctness on the four properties were independent. Under independence, multiplying the four observed property accuracies gives 0.103\%. Assigning every property the same average accuracy instead would give 1.36\%. The observed joint rate exceeds the estimate based on the four individual rates by 0.90 pp ($[-0.09,2.37]$). The interval includes zero, so we cannot establish whether the joint rate differs from this expectation. We also test whether a larger representation improves joint accuracy. On Plancraft, increasing the number of latent coordinates from 8 to 64 raises the number of complete forecasts from zero to four for PCA--MLP and from zero to two for JEPA across 704 inventories.
\section{Discussion and Limitations}\label{sec:conclusion}
\subsection{Choosing a Policy and Predictor Together}
In retail fulfillment, the cost of accepting an order that cannot be filled may exceed the cost of deferring the decision. The value of answering additional questions therefore depends on how often the agent gives an incorrect answer when it would otherwise have abstained. With four-stage JEPA and no CPU limit, frequency-based selection returns 9,382 more correct answers and 16,540 more wrong answers than direct LLM selection. If a correct answer earns one unit, a wrong answer costs $\kappa$ units and abstentions and formatting failures have zero value, the two policies tie at $\kappa=9{,}382/16{,}540\approx0.567$. Higher penalties favor direct LLM selection. This threshold depends on the outcome values and request mix.
The comparison changes if the operator must also limit computation. Suppose the operator can allocate an average of $B=100\,\mu\mathrm{s}$ per incoming request to fallback prediction. We combine each policy's fallback call counts (RQ1) with each predictor's CPU time per forecast (RQ2), pooling all seven slot budgets. Requests that bypass fallback incur zero forecast cost. Estimated mean costs fall within this illustrative budget for three of the 22 combinations (Table~\ref{tab:joint-budget}).
\par\smallskip\noindent\begin{minipage}{\linewidth}\centering\small
\captionsetup{type=table}\caption{\textbf{Choices under a $100\,\mu\mathrm{s}$ budget.} CPU denotes estimated mean forecast time in $\mu\mathrm{s}$ per request. All rows use the same 83,160 requests. Parentheses indicate JEPA stages. Bold marks the lowest cost and the highest precision, recall and micro $F_1$ (percentages).}\label{tab:joint-budget}
\setlength{\tabcolsep}{2pt}
\begin{tabular*}{\linewidth}{@{\extracolsep{\fill}}llrrrr@{}}\toprule
Selection & Predictor & CPU & Precision & Recall & $F_1$\\\midrule
Direct LLM & JEPA (1) & \textbf{28.42} & 46.55 & 28.94 & 35.69\\
Frequency & JEPA (1) & 45.46 & 42.23 & \textbf{39.42} & \textbf{40.78}\\
Direct LLM & JEPA (4) & 97.93 & \textbf{48.25} & 30.00 & 37.00\\\bottomrule
\end{tabular*}\end{minipage}\par\smallskip\noindent
Direct LLM selection with single-stage JEPA minimizes forecast CPU time. With the same tools, four-stage JEPA yields 880 more correct answers across the same 51,706 answered requests and achieves the highest precision. The pooled estimate falls only $2.07\,\mu\mathrm{s}$ below the budget. At fixed slot limits, this combination meets the budget for $K=1,2,3,4$ but exceeds it for $K=0,6,10$. Both single-stage JEPA combinations meet it at every tested slot limit. Raising the allowance from 50 to 200 $\mu\mathrm{s}$ increases the number of feasible combinations from two to five under pooled median timings (Appendix~\ref{app:cost-range}). Four-stage JEPA exceeds the budget with frequency-based selection ($157.4\,\mu\mathrm{s}$), as does the single-stage MLP with either policy ($200.4\,\mu\mathrm{s}$ for direct LLM selection and $324.8\,\mu\mathrm{s}$ for frequency-based selection).
Under the pooled $100\,\mu\mathrm{s}$ budget, the most accurate feasible predictor differs between policies. Frequency-based selection with single-stage JEPA answers 77,628 requests and achieves the highest recall and micro $F_1$. Compared with direct LLM selection and four-stage JEPA, it returns 7,834 more correct answers and 18,088 more wrong answers. These two combinations therefore have equal value at $\kappa=7{,}834/18{,}088\approx0.433$. Lower penalties favor frequency-based selection with single-stage JEPA and higher penalties favor direct LLM selection with four-stage JEPA.
The retail operator may need both confirmation of availability and a count of the units that will remain. Even a reliable availability check cannot establish whether the remaining stock will cover a second order. The load experiment illustrates the same distinction. With standardized ridge decoding, JEPA answers 187 of 200 boundary questions correctly but meets the angular velocity tolerance only nine times. If we hold forecasts fixed and divide the remaining weight equally among the other properties, PCA--MLP overtakes JEPA when angular velocity accounts for more than $67\%$ of questions (Appendix~\ref{app:diagnostics}). A policy could therefore give priority to tools that resolve properties the predictor frequently estimates incorrectly.
\subsection{Scope of the Evidence}
Tool-JEPA compares recorded policies and predictors retrospectively. Testing whether an agent benefits from optimizing both choices together would require a policy that uses estimated costs and prediction errors when ranking tools. Because the language model proposes questions and ranks tools in one response, the replay cannot isolate the contribution of the proposed questions to the ranking. The information available to the predictor also differs across tasks. For discrete and text questions, the predictor receives the question as input. In the reuse study, we withhold all questions and compare only the two latent predictors. How often a direct predictor would answer every question correctly under these conditions remains open.
Our intervals describe variation across trajectories and scenes with one fitted model per configuration. Estimating variation across training runs would require independent fits. The frozen text encoder also introduces information from external training data. On CLEVRER, the interval for the gain from adding motion alone includes zero, so the evidence supports the combined change in input features.
Reweighting the same questions shows how scores depend on the prevalence of uncommon operations. Testing whether an agent adapts as demand changes would require observing its selections over time. Our CPU estimates combine archived calls with measurements of reconstructed workloads on one host. A policy that saves forecast time may spend more time selecting tools. To establish whether an agent meets a response deadline, one would also need to time observation processing, tool execution, hosted calls and answer extraction on the intended platform.
\setlength{\jot}{3pt}
\setlength{\abovedisplayskip}{6pt plus 2pt minus 2pt}
\setlength{\belowdisplayskip}{6pt plus 2pt minus 2pt}
\setlength{\abovedisplayshortskip}{2pt plus 1pt}
\setlength{\belowdisplayshortskip}{4pt plus 1pt minus 1pt}
\setlength{\textfloatsep}{10pt plus 2pt minus 2pt}
\setlength{\dbltextfloatsep}{10pt plus 2pt minus 2pt}
\setlength{\intextsep}{12pt plus 2pt minus 2pt}
\setlength{\floatsep}{8pt plus 2pt minus 2pt}
\captionsetup{skip=4pt}
\titleformat{\subsection}{\normalsize\bfseries}{\thesubsection}{0.5em}{}
\titlespacing*{\subsection}{0pt}{7pt plus 1pt}{3pt}
\section{Conclusion}\label{sec:final}
Choosing tools before a question arrives determines both how often the agent needs a fallback predictor and which properties it must predict. When access to the predictor could cost a slot, frequency-based selection answered more requests correctly than direct selection from observations. It also required more forecast computation and had a higher error rate among returned answers. When every policy could use the same predictor, frequency-based selection led on the observed mix of questions. Both observation-based policies narrowed the gap as questions requiring uncommon operations became more prevalent.
Among predictors evaluated on the same fallback requests, single-stage JEPA used the least CPU time per forecast, while the direct MLP achieved the highest pooled accuracy and PCA--MLP led on physical questions. On the tethered load, changing the decoder reversed the ranking of two predictors. Even the predictor with higher accuracy under standardized ridge decoding met all four requirements on only two of 200 states. An agent should therefore compare tool and predictor combinations on the requests it expects to receive, measuring both the CPU time per request and how often one forecast supplies every answer the decision requires.
\section*{Acknowledgements}\label{sec:acknowledgements}
This research was supported by HPE Labs and the MIND Lab at the University of Alabama. Any opinions, findings, conclusions, or recommendations expressed in this material are those of the authors and do not necessarily reflect the views of the HPE Labs, MIND Lab or the University of Alabama.
\clearpage
\begingroup
\let\balance\relax
\setlength{\bibsep}{3.4pt plus 0.3pt minus 0.3pt}
\bibliographystyle{unsrtnat}
\bibliography{references}
\endgroup
\onecolumn
\appendix
\normalsize
\captionsetup{hypcap=false,font=small,skip=3pt}
\renewcommand{\arraystretch}{1.00}
\titlespacing*{\section}{0pt}{7pt}{4pt}
\titlespacing*{\subsection}{0pt}{6pt}{3pt}
\section{Simulation protocol and experimental details}\label{app:protocol}
\noindent\begin{minipage}[t]{1\textwidth}
\vspace{0pt}
\centering
\small
\captionof{table}{Operational differences across simulation environments. The agent observes the second column before acquiring tools, receives the third column after committing to $\mathcal{T}$, and routes unresolved cases to the final column.}
\label{tab:domain-execution}
\begin{tabular}{
    >{\raggedright\arraybackslash}p{0.13\textwidth}
    >{\raggedright\arraybackslash}p{0.23\textwidth}
    >{\raggedright\arraybackslash}p{0.19\textwidth}
    >{\raggedright\arraybackslash}p{0.19\textwidth}
    >{\raggedright\arraybackslash}p{0.16\textwidth}}
\toprule
Environment &
Observation before acquisition &
Information revealed afterward &
Available computations &
Fallback target \\
\midrule
Plancraft &
Inventory and action &
Candidate successor inventories &
Transfer, crafting, smelting, and retrieval &
Successor inventory choice \\
\addlinespace
ScienceWorld &
Environment context, action, and interaction history &
Candidate observations, rewards, and inventories &
Action-specific transition rules and retrieval &
Successor transition choice \\
\addlinespace
CLEVRER &
Object attributes and partial motion &
Scene question and applicable answer choices &
Counting, motion projection, proximity, and removal &
Choice, choice set, or short answer \\
\addlinespace
SimPhysQA &
Initial motion, controller, and scheduled events &
Target quantity and prediction horizon &
Dynamics integration, learned transitions, and readouts &
Future physical state \\
\bottomrule
\end{tabular}
\end{minipage}\par\medskip
\paragraph{Scenarios and information available to the agent.} We retain 496 Plancraft inventory questions from 324 trajectories after excluding 100 pilot trajectories and cases with a single candidate~\citep{dagan2025plancraft}. In ScienceWorld~\citep{wang2022scienceworld}, the 194 questions span 100 source groups. The agent observes the environment context, current action and up to the final 3,500 characters of interaction history. For CLEVRER~\citep{yi2020clevrer}, we select 200 questions from 100 scenes disjoint from the development scenes. The observation covers roughly the first quarter of the sequence through the cutoff frame. We withhold subsequent trajectories and collision annotations. In SimPhysQA~\citep{simphysqa2026}, 100 questions cover 25 arm and 25 load trajectories. The agent receives the first $0.2\,\mathrm{s}$ of motion, controller parameters and scheduled events. Questions concern the state at one or two seconds.
\medskip
\paragraph{Initial tool allocation.} To ensure that all policies start with the same opportunities, we construct $\mathcal T_0$ once per source group. For each operation we hash the seed (41), environment, source group identifier and operation identifier with SHA-256. We sort by the resulting values and retain the first $\operatorname{round}(|\mathcal C|/2)$ operations, rounding ties to the nearest even integer. This assigns 6 of 12 operations in Plancraft, 6 of 13 in ScienceWorld, 6 of 12 in CLEVRER, 3 of 6 for the robotic arm and 4 of 7 for the tethered load. Every model, budget, prompt and acquisition policy for that group uses this allocation.
\paragraph{Acquisition conditions in the fallback study.} We estimate operation frequencies from up to 1,000 development instances in each discrete or text-based task and from the computation paths for the physical development trajectories. Ties follow lexicographic order of operation identifiers. For direct LLM selection, GPT-4.1, GPT-4.1-mini and Llama-3.3-70B-Instruct return tool identifiers directly. The evaluation scores the consequences of these selections for answering the withheld questions. Two independent prompt choices give four conditions. The first asks the acquisition model to inspect the state, actions and temporal changes. The second asks the hosted answerer to check candidates against the evidence and abstain if the evidence is insufficient. Each instruction can be present or absent. We use temperature zero, a maximum of 900 output tokens and at most one retry to correct an invalid format.
\paragraph{Deciding whether an operation supplies an answer.} Plancraft and ScienceWorld execute installed transition rules deterministically. For rules that require calibration we hold out 30\% of the development groups and authorize a rule to answer only after at least three distinct decisions with zero errors. The executor then considers exact and nearest development transitions when those retrieval operations are available. CLEVRER answers supported counting questions directly. Object counts, observed motion, velocity projections and proximity estimates can also supply evidence for an answerer. In SimPhysQA we check the dependencies of a fourth-order Runge--Kutta integrator for the load or a learned transition model and physical readouts for the arm. We log the call when the executor reaches the hosted answerer or the physical predictor. This timing preserves invalid hosted answers in the comparison and distinguishes them from failures to acquire an operation.
\subsection{Controlled selection and question distributions}\label{app:mix}
\paragraph{Matched cases.} The 142,560 archived first responses cover 990 questions, six positive slot budgets, three acquisition models, four prompt conditions and two LLM policies. For each acquisition prompt, the two conditions that differ only in the instructions to the answerer yield identical rankings. Counting each pair once gives 35,640 cases per policy, which we also use to evaluate frequency-based selection. The fallback study retains both answer-guidance conditions and includes $K=0$.
\paragraph{Validation and ties.} After stripping an enclosing code fence, we require a JSON object whose \texttt{operation\_ids} field is a list of strings. We ignore auxiliary fields, remove repeated and ineligible identifiers and exclude the guaranteed predictor before truncation. An invalid response leaves $A=\varnothing$ without a retry. The comparison measures the effect of asking for predicted questions on the resulting selections. It cannot isolate how the model used any particular question. For frequency, if $h$ operations rank strictly above the cutoff and $t$ tie at it, we retain the $h$ and average the outcomes over all $\binom{t}{K-h}$ possible subsets of the tied operations. When all eligible operations fit, we retain them all.
\paragraph{Development counts.} To determine whether an operation occurs in fewer than 20\% of development questions, we use the following denominators, with separate catalogs for the two physical systems. The counts are 876 for Plancraft, 497 for ScienceWorld, 689 for CLEVRER, 150 for the arm and 100 for the load. We count each question that requires at least one uncommon operation once, even if several are necessary. Table~\ref{tab:mix-detail} reports reweighted accuracy. The numbers of such questions are 172, 74, 24 and 17 in Plancraft, ScienceWorld, CLEVRER and SimPhysQA, respectively.
\paragraph{Question distributions.} Let $p_d$ be dataset $d$'s share of the 990 questions and $a_{\pi,d,b}(K)$ the system accuracy of policy $\pi$ at budget $K$, averaged over models and prompts. Questions requiring an uncommon operation ($b=1$) receive share $\alpha$ within each dataset and the rest ($b=0$) receive $1-\alpha$. Thus
\[
 A_\pi(\alpha,K)=\sum_d p_d\big[(1-\alpha)a_{\pi,d,0}(K)+\alpha a_{\pi,d,1}(K)\big].
\]
Define $\Delta_{\mathrm{acq}}X=X_\pi-X_{\mathrm{freq}}$ relative to frequency-based selection. Figure~\ref{fig:selection-shift} averages $100\,\Delta_{\mathrm{acq}}A(\alpha,K)$ over budgets. For the observed mix we use each dataset's empirical share in place of $\alpha$.
\par\medskip\noindent\begin{minipage}{\linewidth}\centering\small
\captionof{table}{\textbf{System accuracy (\%) under reweighting.} Each column gives the within-dataset share $\alpha$ of questions requiring uncommon operations. We average over the six positive budgets. Figure~\ref{fig:selection-shift} uses differences computed before rounding.}\label{tab:mix-detail}
\begin{tabular}{@{}lrrrrr@{}}\toprule
Policy & 0\% & 25\% & 50\% & 75\% & 100\%\\\midrule
Frequency & 49.44 & 44.83 & 40.21 & 35.60 & 30.99\\
Direct LLM & 47.30 & 43.18 & 39.06 & 34.93 & 30.81\\
Predicted questions & 47.79 & 43.60 & 39.40 & 35.21 & 31.02\\\bottomrule
\end{tabular}\end{minipage}\par
\section{Evaluation cohorts and predictor implementation}\label{app:models}
The selection study counts all requests, whereas the comparison of predictors concerns those that reach fallback. Of 990 questions from 574 source groups, 873 questions from 529 groups reach fallback at least once. These include 417 Plancraft, 179 ScienceWorld, 200 CLEVRER and 77 SimPhysQA questions. Each predictor receives all 100,296 recorded calls. Repeated calls contribute to the workload, so we include them in the accuracy calculation and resample entire source groups to account for dependence.\par\medskip
\noindent\begin{minipage}[t]{.485\textwidth}
\vspace{0pt}
\centering
\small
\captionof{table}{\textbf{Exposure to fallback prediction across simulation environments.} The second column counts all evaluation questions, each in 168 settings. The third counts source groups with at least one fallback call. Reach denotes the percentage of all question-setting pairs that invoke a fallback predictor.}
\label{tab:exp-reach}
\setlength{\tabcolsep}{3pt}
\begin{tabular}{@{}lrrrr@{}}
\toprule
Domain & Questions & Groups & Calls & Reach \\
\midrule
Plancraft    & 496 & 289 & 51,744 & 62.10\% \\
ScienceWorld & 194 & 100 & 21,466 & 65.86\% \\
CLEVRER      & 200 & 100 & 23,652 & 70.39\% \\
SimPhysQA    & 100 & 40  & 3,434  & 20.44\% \\
\midrule
\textbf{Total} &
\textbf{990} &
\textbf{529} &
\textbf{100,296} &
\textbf{60.30\%} \\
\bottomrule
\end{tabular}
\end{minipage}\hfill%
\begin{minipage}[t]{.485\textwidth}
\vspace{0pt}
\centering
\small
\captionof{table}{\textbf{Independent evaluation of future-state representations.} Each future state supports a fixed set of questions. The model generates one forecast before observing their individual targets.}
\label{tab:controlled-cohort}
\setlength{\tabcolsep}{3pt}
\begin{tabular}{@{}lrrrr@{}}
\toprule
Task &
Groups &
Futures &
$|Q_s|$ &
Questions \\
\midrule
Plancraft       & 95  & 704 & 4 & 2,816 \\
Robotic arm     & 100 & 200 & 6 & 1,200 \\
Tethered load   & 100 & 200 & 4 & 800 \\
\midrule
\textbf{Total} &
\textbf{295} &
\textbf{1,104} &
--- &
\textbf{4,816} \\
\bottomrule
\end{tabular}
\end{minipage}\par
\paragraph{Constructing targets for matched comparisons.} We represent a string by a vector $b(\cdot)$ of 64 signed hash features for lowercased unigrams and adjacent bigrams. We weight a term with count $n$ by $\log(1+n)$ and normalize the vector to unit length. The observation, question and mean of the candidate vectors occupy separate input fields. For short answers we use a fixed placeholder for the candidate field. A one-hot indicator specifies the answer format. If $J$ indexes the correct subset of $m$ options, the target is $v(J)=m^{-1}\sum_{j\in J}b(a_j)$, with the empty set mapped to zero. The denominator counts all options, so it remains fixed when the number of selected options changes. We choose the candidate or subset closest to the prediction in squared Euclidean distance and use the same distance to choose among short answers in the normalized development vocabulary. We score short answers by normalized exact match. The physical predictors receive the observed sequence, controller parameters, scheduled events and horizon. They predict the concatenated state coordinates. We threshold Boolean outputs at $0.5$ and evaluate numerical outputs by Equation~\eqref{eq:numerical-tolerance}.
\paragraph{Original answerers.} The original executor supplies the hosted answerer with the observation, revealed question, applicable choices and evidence from installed tools. It uses an ensemble of 100 extremely randomized trees for physical prediction. The original direct models score text candidates separately using features for observation, question, candidate and token overlap. They reduce up to 20,000 term frequency--inverse document frequency features to at most 64 coordinates by truncated singular value decomposition. They choose the top candidate for a single answer, retain scores of at least $0.5$ for multiple answers and use normalized matches in a development vocabulary for short answers. The original PCA--MLP and JEPA estimate target representations. For physical prediction the original direct models and PCA--MLP use the final observed state and controls, while JEPA receives the entire observed sequence. These differences motivate the matched comparisons in Section~\ref{sec:experiments}.
\subsection{Training, model selection and uncertainty}\label{sec:implementation}
\paragraph{Separation of fitting and evaluation.} We fit local predictors for discrete and text-based questions on the development partitions and estimate preprocessing statistics from the fitting data. For the main physical evaluation we allocate 75 trajectories per system to fitting, 25 to development and 25 to evaluation. Each fitting trajectory supplies four targets by crossing the one- and two-second horizons with the presence or absence of a scheduled event. The evaluation uses scheduled interventions. The physical forecast-reuse study instead uses two horizons under scheduled interventions, giving 150 training futures per system. All questions derived from a given future share its forecast. We use model seed 41.
\paragraph{Single-stage estimators.} We use 100 extremely randomized trees with at least two examples per leaf and a penalty of 2 for direct ridge regression. The direct neural network and the principal-component predictor in the agent evaluation use two hidden layers of 64 and 32 rectified linear units for up to 300 iterations. We retain enough principal components to explain at least 99\% of standardized target variance. This criterion allows the number of coordinates to vary with the target. In the separate reuse study, we fix the number in advance so that PCA--MLP and JEPA predict representations of equal dimension. For this comparison, PCA--MLP uses one hidden layer with 64 hyperbolic tangent units and follows the same optimization schedule as JEPA.
\paragraph{Learning and decoding the joint embedding.} The online encoder applies a learned affine map followed by a hyperbolic tangent. The predictor has one hidden layer of 64 hyperbolic tangent units and the reconstruction head is linear. We train for 120 epochs with Adam, learning rate $10^{-3}$, batches of 32 and target momentum $0.98$. For known-state evaluation we encode the reference state with the moving target encoder. The native JEPA head learned to decode the online encoder during training. To compare representations under the same readout procedure we fit one ridge regression per representation on the codes of the known fitting states, using the full state as the regression target. We estimate code means and scales on these examples once and reuse them for both known and predicted codes. The regression therefore receives no forecast errors during fitting. This distinction matters when predictions lie outside the range of the training codes.
\subsection{Squared-error gradient boosting}\label{sec:boosting}
For squared loss $\tfrac12\|\tilde v-F(u_{\mathrm{pred}})\|_2^2$, the negative gradient equals the residual in standardized target coordinates~\citep{friedman2001boosting}. Starting with $F_0=0$, we fit each learner to this residual.
\begin{equation}\label{eq:boosting}
\begin{aligned}
\delta_i^{(m)} &= \tilde v^{(i)} - F_{m-1}(u_{\mathrm{pred}}^{(i)}),\\
h_m &= \operatorname{Fit}_{\mathcal{H}_m}\bigl(\{(u_{\mathrm{pred}}^{(i)}, \delta_i^{(m)})\}_i\bigr),\\
F_m(u_{\mathrm{pred}}) &= F_{m-1}(u_{\mathrm{pred}}) + \eta_m h_m(u_{\mathrm{pred}}).
\end{aligned}
\end{equation}
Here $\mathcal H_m$ is the family of learner $h_m$ and $\eta_m$ is its weight. At each stage after the first, the residual is the difference between the target and the current estimate. A latent learner predicts a representation of that difference and decodes it into a correction. We restore the original units and apply the answer rule once, after the last stage. We either fix the family or select it at each stage by held-out squared error and refit the sequence on all fitting groups.
\paragraph{Selecting residual learners.} The first learner in Equation~\eqref{eq:boosting} has weight one. Each of the next three contributes one quarter of its predicted correction. With a fixed family, the first stage also serves as the single-stage control. For mixed ensembles we reserve approximately 20\% of the fitting source groups, then compare the squared error of each candidate after adding its weighted correction to the current estimate. We select the lowest-error candidate at each stage, independently for each physical system, and refit the selected sequence using all fitting groups. This criterion measures the estimated target before the answer rule discretizes it.
\paragraph{Paired uncertainty estimates.} We draw the original number of source groups with replacement within each environment. A group drawn twice contributes both copies of all its questions, horizons and settings. We use the same draws for the two predictors and recompute each accuracy with the denominators in that draw. We report the 2.5th and 97.5th percentiles of 5,000 paired differences. The 20 comparisons of four stages against one and the 20 comparisons of mixed and fixed families are exploratory. We report their intervals without multiplicity adjustment and treat rankings and comparisons between policies as descriptive. For the additional coverage, precision, recall and micro $F_1$ contrasts, we similarly resample the 574 source groups within datasets in 5,000 paired draws (seed 4101) and recompute each ratio. We report frequency minus direct LLM selection for these contrasts. The controlled question-mix analysis uses 10,000 draws (seed 4102) as specified in Section~\ref{sec:selection-replay}.
\section{Tool acquisition and gradient boosting}\label{app:comparisons}
\noindent\begin{minipage}[t]{.485\textwidth}
\vspace{0pt}
\centering
\small
\captionof{table}{\textbf{Effect of acquisition policy on four-stage JEPA.} Direct LLM denotes tool selection without explicit question prediction. Domain rows report correct answers over fallback calls. Each policy encounters 83,160 question-setting pairs. Call-weighted accuracy pools fallback calls, while domain-weighted accuracy assigns equal weight to the four environments. System accuracy includes all questions, including abstentions. Precision conditions on returned answers.}
\label{tab:res-policy}
\setlength{\tabcolsep}{3pt}
\begin{tabular}{@{}lrr@{}}
\toprule
& Direct LLM & Frequency \\
\midrule
Plancraft
& 6,212/19,620 & 10,044/32,124 \\
ScienceWorld
& 5,312/8,482 & 7,992/12,984 \\
CLEVRER
& 1,760/8,148 & 3,264/15,504 \\
SimPhysQA
& 634/2,042 & 504/1,392 \\
\midrule
Total fallback calls
& 38,292 & 62,004 \\
Correct fallback answers
& 13,918 & 21,804 \\
Fallback reach
& 46.05\% & 74.56\% \\
\midrule
$A_{\mathrm{call}}$
& \textbf{36.35\%} & 35.17\% \\
$A_{\mathrm{domain}}$
& 36.73\% & \textbf{37.52\%} \\
Precision
& \textbf{48.25\%} & 44.23\% \\
System accuracy
& 30.00\% & \textbf{41.28\%} \\
\bottomrule
\end{tabular}
\end{minipage}\hfill%
\begin{minipage}[t]{.485\textwidth}
\vspace{0pt}
\centering
\small
\captionof{table}{\textbf{Effect of the acquisition budget.} Each budget contributes 23,760 question-setting pairs. Reach denotes the fraction invoking a fallback. Four-stage JEPA accuracy on calls uses only this subset. System accuracy includes every question-setting pair. All accuracy and reach values are percentages.}
\label{tab:res-budget}
\setlength{\tabcolsep}{3pt}
\begin{tabular}{@{}rrrrrr@{}}
\toprule
& & & JEPA & \multicolumn{2}{c}{System} \\
\cmidrule(l){5-6}
$K$ & Calls & Reach & Acc. & JEPA & Original \\
\midrule
0  & 11,664 & 49.09 & 36.42 & 27.37 & 29.55 \\
1  & 14,448 & 60.81 & 35.22 & 33.02 & 35.89 \\
2  & 14,566 & 61.30 & 36.00 & 36.06 & 38.32 \\
3  & 14,046 & 59.12 & 36.00 & 36.91 & 39.60 \\
4  & 14,138 & 59.50 & 36.04 & 37.10 & 39.73 \\
6  & 16,492 & 69.41 & 34.97 & \textbf{40.24}
   & \textbf{44.04} \\
10 & 14,942 & 62.89 & 34.95 & 38.80 & 42.35 \\
\bottomrule
\end{tabular}
\end{minipage}\par
\medskip
\noindent\begin{minipage}[t]{1\textwidth}
\vspace{0pt}
\centering
\small
\captionof{table}{\textbf{Effect of gradient boosting on direct and latent fallback predictors.} The first five numerical columns report the change in fallback accuracy between four stages and the matched first stage, in percentage points. The remaining columns characterize JEPA's paired changes in correctness. Fixed and lost denote previously incorrect and previously correct answers, respectively, whose correctness changes after boosting. Confidence intervals refer to the JEPA fallback accuracy difference. System gain divides the same net change in correct answers by all question-setting pairs.}
\label{tab:res-boost}
\setlength{\tabcolsep}{3pt}
\begin{tabular*}{\linewidth}{@{\extracolsep{\fill}}lrrrrrrrrr@{}}
\toprule
&
\multicolumn{5}{c}{Four stages minus one stage (pp)} &
\multicolumn{4}{c}{JEPA paired comparison} \\
\cmidrule(lr){2-6}
\cmidrule(l){7-10}
Domain &
Extra Trees &
Ridge &
MLP &
PCA--MLP &
JEPA &
Fixed &
Lost &
95\% CI (pp) &
System gain (pp) \\
\midrule
Plancraft
& $+0.32$ & $-0.63$ & $\mathbf{-4.04}$
& $-2.95$ & $\mathbf{+2.75}$
& 1,994 & 572 & $[0.64,5.02]$ & $+1.71$ \\
ScienceWorld
& $-0.89$ & $0.00$ & $+1.90$
& $+1.24$ & $+1.68$
& 1,086 & 726 & $[-2.79,6.14]$ & $+1.10$ \\
CLEVRER
& $+0.31$ & $+0.03$ & $+1.45$
& $+2.35$ & $+2.71$
& 1,128 & 486 & $[-0.92,6.50]$ & $+1.91$ \\
SimPhysQA
& $+1.57$ & $0.00$ & $-0.35$
& $-2.62$ & $+0.12$
& 76 & 72 & $[-4.43,4.52]$ & $+0.02$ \\
\bottomrule
\end{tabular*}
\end{minipage}\par\medskip
\noindent\begin{minipage}[t]{1\textwidth}
\vspace{0pt}
\centering
\small
\captionof{table}{\textbf{Selecting different predictor families at successive boosting stages.} The heterogeneous ensemble selects the learner minimizing the post-update mean-squared error on held-out fitting groups. The reported accuracies use independent evaluation groups. R denotes ridge regression, T denotes Extra Trees, M denotes the direct MLP, and J denotes JEPA. The final column compares the mixed ensemble against four-stage JEPA in percentage points.}
\label{tab:res-mixed}
\setlength{\tabcolsep}{5pt}
\begin{tabular}{@{}llrrr@{}}
\toprule
Domain &
Selected sequence &
Mixed (\%) &
JEPA (\%) &
Difference [95\% CI] \\
\midrule
Plancraft
& R, J, J, J
& 21.37 & \textbf{31.42}
& $-10.05\;[-15.40,-4.64]$ \\
ScienceWorld
& R, T, T, T
& \textbf{70.35} & 61.98
& $+8.38\;[1.18,15.71]$ \\
CLEVRER
& T, R, R, R
& \textbf{28.30} & 21.24
& $+7.06\;[0.17,13.87]$ \\
SimPhysQA
& Arm: T, M, R, R
& \textbf{36.40} & 33.14
& $+3.26\;[-4.32,11.42]$ \\
& Load: T, T, T, T
& & & \\
\bottomrule
\end{tabular}
\end{minipage}\par
\subsection{Effect of the choice and number of learners}\label{app:corrections}
\paragraph{Selecting the corrections.} Choosing each learner by held-out squared error yields 70.35\% on ScienceWorld and 28.30\% on CLEVRER, gains of 8.38 and 7.06 pp over four-stage JEPA. On Plancraft the mixed ensemble starts with ridge and uses JEPA for all three corrections. It trails four-stage JEPA by 10.05 pp (Table~\ref{tab:res-mixed}). Reducing vector error improves accuracy only when it corrects a discrete answer or brings a prediction within tolerance.
\paragraph{Benefit across all questions.} Across domains, the three additional JEPA stages correct 4,284 errors and introduce 1,856. The same net gain of 2,428 correct answers represents 2.42 pp among fallback calls and 1.46 pp among all requests because the additional stages affect only requests that reach the predictor. A larger fraction of CLEVRER requests reach the predictor, so its system gain exceeds that on Plancraft (1.91 versus 1.71 pp) despite a smaller gain per call. Against the original executor, four-stage JEPA gains 5,057 answers on ScienceWorld and loses 3,236 on Plancraft, 6,218 on CLEVRER and 352 on SimPhysQA. Replacing the original executor with four-stage JEPA therefore yields 4,749 fewer correct answers overall ($-2.86$ pp).
\section{Diagnostics for tool acquisition and state recovery}\label{app:diagnostics}
\subsection{How often can the agent return an answer?}
In the fallback study, we count each question once per setting and classify the outcome before comparing correctness. The original executor and its replacements use the same recorded acquisitions. Each matched predictor supplies an answer whenever execution reaches the designated fallback. We can therefore distinguish three outcomes for the matched agent. After valid acquisition, the agent returns an answer from a domain operation or a fallback predictor. It abstains if neither path is available. A second invalid acquisition response ends the attempt before the executor sees the question. An invalid hosted \emph{answer} occurs later and counts as a fallback call in the replay. These distinctions explain why subtracting tool answers from the total number of cases overestimates the number of fallback calls.\par
\medskip
\noindent\begin{minipage}{\linewidth}
\centering\small
\captionof{table}{\textbf{Outcomes of direct LLM selection by model and prompt condition.} Each row reports one prompt condition at a time. The two conditions named in each row have identical counts, so each row occurs twice in the aggregate. The first three counts sum to $990\times7=6{,}930$. Each budget column counts returned answers out of 990. A format error means that acquisition failed validation after one retry. The final row gives the frequency policy per model and prompt.}\label{tab:route-audit}
\setlength{\tabcolsep}{6pt}\renewcommand{\arraystretch}{1.00}
\begin{tabular}{@{}llrrrrrr@{}}
\toprule
& & \multicolumn{3}{c}{All seven budgets} & \multicolumn{3}{c}{Answers by budget}\\
\cmidrule(lr){3-5}\cmidrule(l){6-8}
Acquisition & Guidance & Answers & Abstentions & Format errors & $K=6$ & $K=10$ & Change \\
\midrule
GPT-4.1 & None or answer only & 4,557 & 2,373 & 0 & 791 & 683 & $-108$\\
 & Acquisition or both & 4,603 & 2,316 & 11 & 856 & 662 & $-194$\\
GPT-4.1-mini & None or answer only & 4,882 & 2,048 & 0 & 901 & 869 & $-32$\\
 & Acquisition or both & 4,829 & 2,101 & 0 & 887 & 848 & $-39$\\
Llama-3.3-70B & None or answer only & 3,707 & 1,500 & 1,723 & 705 & 563 & $-142$\\
 & Acquisition or both & 3,275 & 1,344 & 2,311 & 588 & 442 & $-146$\\
\midrule
Frequency & Each condition & 6,469 & 461 & 0 & 990 & 990 & 0\\
\bottomrule
\end{tabular}
\end{minipage}\par
\medskip
\paragraph{Coverage and correctness.} Direct LLM selection returns 51,706 answers and the frequency policy returns 77,628. Direct LLM selection returns 25,922 fewer answers because it incurs 17,832 more abstentions and 8,090 more acquisition errors. Equivalently, frequency-based selection supplies 23,712 more predictions and 2,210 more answers from other operations. These counts measure coverage regardless of correctness. For example, under direct LLM selection, 11,032 of the 13,414 answers from other operations are correct. Under frequency-based selection, 12,528 of the 15,624 are correct. At $K=10$, all eligible tools fit within the budget. We validate the type of the returned list and retain distinct eligible identifiers in the order requested. The executor never adds an omitted operation to fill unused capacity. GPT-4.1-mini illustrates the consequence of this distinction. Across its four prompt conditions it produces no acquisition format errors, yet abstentions increase from 384 at $K=6$ to 526 at $K=10$. The comparison measures coverage under two separately requested toolsets. It does not estimate the effect of adding tools to a fixed set.
\par\smallskip\noindent\makebox[\linewidth][c]{\begin{minipage}{.61\linewidth}
\centering\small
\captionof{table}{\textbf{Coverage under direct LLM selection and frequency-based selection.} Each model contributes 27,720 cases. Coverage is the percentage of cases with an answer from a tool or a matched predictor. We repeat the frequency policy over the same settings.}\label{tab:coverage-model}
\small\setlength{\tabcolsep}{2.4pt}
\begin{tabular*}{\linewidth}{@{\extracolsep{\fill}}lrrr@{}}
\toprule
Policy & Abstentions & Format errors & Coverage\\
\midrule
GPT-4.1 & 9,378 & 22 & 66.09\%\\
GPT-4.1-mini & 8,298 & 0 & 70.06\%\\
Llama-3.3-70B & 5,688 & 8,068 & 50.38\%\\
Frequency & 1,844 & 0 & 93.35\%\\
\bottomrule
\end{tabular*}
\end{minipage}}\par\smallskip
\paragraph{Transitions between outcomes.} Under direct LLM selection with four-stage JEPA, 23,364 requests end in abstention and 8,090 in format failure, compared with 5,532 and zero for frequency. Of the questions answered by direct selection, 42 correct and 22 incorrect answers become abstentions under frequency. In total, direct selection yields 24,950 correct and 26,756 wrong answers. Frequency yields 34,332 correct and 43,296 wrong answers. Errors constitute 51.75\% and 55.77\% of returned answers, respectively. Under guaranteed fallback, invalid initial plans occur for 29.09\% of selections guided by predicted questions and 40.11\% of direct LLM selections. The agent can still answer using the initial tools and fallback in these cases.
\subsection{Interpreting the fallback-off comparison}\label{app:off}
Table~\ref{tab:reliability} uses the recorded execution path. The archived off condition treats answers from the hosted answerer, the physical fallback and the nearest development transition as abstentions. Only the first two paths count as predictor calls. Nearest-transition retrieval supplies 676 ScienceWorld answers (488 correct) under direct LLM selection and 792 (600 correct) under frequency-based selection. For example, the 51,706 responses under direct selection comprise 12,738 retained in the off condition, 676 retrieved answers and 38,292 predictions. The corresponding counts under frequency are 14,832, 792 and 62,004, totaling 77,628. The on--off difference therefore includes retrieval. Neither condition uses a confidence threshold.
\paragraph{Robustness across acquisition models.} Llama accounts for 8,068 of 8,090 invalid selections (Table~\ref{tab:coverage-model}). Restricting the comparison to GPT-4.1 and GPT-4.1-mini gives 37,742 answers in 55,440 cases (68.08\%) against 51,752 (93.35\%) for frequency-based selection. Of the 14,010 additional answers, 13,988 correspond to fewer abstentions and 22 to fewer invalid selections. The coverage difference therefore persists among models that almost always supply a valid selection.
\paragraph{Budget and utilization.} With four-stage JEPA, system accuracy pooled across policies increases from 27.37\% at $K=0$ to 40.24\% at $K=6$ and reaches 38.80\% at $K=10$ (Table~\ref{tab:res-budget}). At $K=10$ all tools fit, but direct LLM selection incurs 876 more abstentions and 446 more invalid selections than at $K=6$. Coverage falls for every LLM and prompt combination (Table~\ref{tab:route-audit}). Fresh selections at each budget can omit previously selected tools.
\subsection{How policy changes the distribution of calls}\label{app:composition}
\paragraph{Comparing acquisition policies.} A policy that generates $n_d$ calls with accuracy $a_d$ in domain $d$ places more weight on some domains than others. Equation~\eqref{eq:policy-weights} compares accuracy on a uniformly chosen call with accuracy when we first choose one of $N_{\mathrm{dom}}$ domains uniformly and then a call within it.
\begin{equation}\label{eq:policy-weights}
\begin{aligned}
A_{\mathrm{call}} &= \frac{\sum_{d=1}^{N_{\mathrm{dom}}} n_d a_d}{\sum_{d=1}^{N_{\mathrm{dom}}} n_d},\\
A_{\mathrm{domain}} &= \frac{1}{N_{\mathrm{dom}}} \sum_{d=1}^{N_{\mathrm{dom}}} a_d.
\end{aligned}
\end{equation}
Both summaries use each policy's own calls. We also report system accuracy on the common set of $N$ cases to measure the consequences of differences in coverage.
\paragraph{Composition of the fallback workload.}
In the fallback study, frequency-based and direct LLM selection leave different sets of questions to the fallback predictor. When we pool each policy's calls, fallback accuracy is 0.35 to 3.13 pp higher under direct LLM selection for all 17 answerers. Giving each domain equal weight reverses 11 comparisons (Table~\ref{tab:res-matrix}). With pretrained features direct LLM selection leads on pooled calls for 9 of 11 variants and on equal-domain accuracy for none. To explain the difference, let $w_d$ be a domain's share of calls and $a_d$ the predictor's accuracy on those calls. Here $\Delta_{\mathrm{acq}}$ subtracts the frequency-based value from the direct LLM value, and a bar denotes their mean. Expanding Equation~\eqref{eq:policy-weights} yields
\begin{equation}\label{eq:policy-decomposition}
\begin{aligned}
\Delta_{\mathrm{acq}} A_{\mathrm{call}} & = \underbrace{\sum_d (\Delta_{\mathrm{acq}} w_d)\,\bar{a}_d}_{\text{Domain composition}} \\
 &\quad + \underbrace{\sum_d \bar{w}_d\,\Delta_{\mathrm{acq}} a_d}_{\text{Within-domain accuracy}} .
\end{aligned}
\end{equation}
For four-stage JEPA, the 1.18 pp advantage of direct LLM selection comprises 0.815 pp from domain composition and 0.366 pp from within-domain differences (Equation~\eqref{eq:policy-decomposition}). Even within a domain, the policies can send different questions to the predictor, so this second term also reflects which questions the selected tools resolve. SimPhysQA accounts for 5.33\% of calls under direct LLM selection and 2.25\% under frequency-based selection. Equal weighting gives this domain, where frequency leads by 5.16 pp, a quarter of the total weight. Across domains direct LLM selection then trails by 0.79 pp.
\subsection{Recovery of individual properties from a common forecast}\label{app:recovery}
\paragraph{State coordinates and scoring.} The arm state comprises two joint angles, their angular velocities, three tip coordinates, and a joint-limit indicator. We score four scalar joint quantities, the tip position as one vector and the joint-limit event. The load state comprises three coordinates each for load position, support position, and support velocity, along with swing angle, angular velocity, and a boundary indicator. We query load position as one vector, both angular quantities separately, and the indicator. A position passes only if every component is within $0.01\,\mathrm{m}$ of its target. The absolute tolerances for angle and angular velocity are $0.01\,\mathrm{rad}$ and $0.02\,\mathrm{rad/s}$, respectively. We set $\epsilon_{\mathrm{rel}}=0$. We threshold indicators at $0.5$. For Plancraft, we encode each of 46 slots with ten item bits and a count. We threshold each bit at $0.5$, require an exact identity match, and round counts to integers clipped to $[0,64]$.
\par\medskip\noindent\begin{minipage}{\linewidth}
\centering
\small
\captionof{table}{\textbf{Recovering individual and joint properties of a future state.} The true-code condition supplies the encoding of the ground-truth future state. The forecast condition supplies the representation predicted from the observation and controls. Native decoders use each model's original reconstruction procedure. Matched decoders use separate ridge regressions with standardized codes, identical supervision and unit penalty. The gap reports matched JEPA minus matched PCA--MLP accuracy in percentage points with 95\% source-group bootstrap intervals. The final columns count future states for which every associated question is answered correctly under matched decoding.}
\label{tab:res-state}
\renewcommand{\arraystretch}{1.00}
\setlength{\tabcolsep}{3pt}
\begin{tabular*}{\linewidth}{@{\extracolsep{\fill}}llrrrrrrrr@{}}
\toprule
& & &
\multicolumn{2}{c}{Native (\%)} &
\multicolumn{2}{c}{Matched (\%)} &
&
\multicolumn{2}{c}{All correct} \\
\cmidrule(lr){4-5}
\cmidrule(lr){6-7}
\cmidrule(l){9-10}
Code &
Task &
Questions &
PCA & JEPA &
PCA & JEPA &
Gap [95\% CI] &
PCA & JEPA \\
\midrule
True
& Plancraft
& 2,816 & 24.47 & 23.12 & 24.43 & 23.26
& $-1.17\;[-2.40,0.11]$
& 0/704 & 0/704 \\
& Robotic arm
& 1,200 & 100.00 & 17.33 & 79.67 & 17.83
& $-61.83\;[-63.83,-59.83]$
& 41/200 & 0/200 \\
& Tethered load
& 800 & 100.00 & 31.00 & 100.00 & 38.12
& $-61.88\;[-64.50,-59.25]$
& 200/200 & 1/200 \\
\midrule
Forecast
& Plancraft
& 2,816 & 24.75 & 21.98 & \textbf{24.75} & 21.70
& $-3.05\;[-4.57,-1.46]$
& 0/704 & 0/704 \\
& Robotic arm
& 1,200 & 17.58 & 16.08 & \textbf{18.00} & 11.08
& $-6.92\;[-8.83,-5.00]$
& 0/200 & 0/200 \\
& Tethered load
& 800 & 36.12 & 26.50 & 18.88 & \textbf{34.12}
& $+15.25\;[11.62,19.00]$
& 0/200 & 2/200 \\
\bottomrule
\end{tabular*}
\end{minipage}\par
\paragraph{What the known state reveals.} When we encode the true load states with PCA, both inverse PCA and standardized ridge regression recover all 800 answers. The two decoders differ in accuracy only when we substitute predicted codes. For JEPA, standardized ridge regression recovers 305 answers from the encoded reference states. A trainable linear encoder initialized from PCA with increased reconstruction weight raises that count to 800, yet recovers 297 answers after forecasting. On the arm this intervention increases recovery from known codes from 17.83\% to 77.67\% and forecast accuracy from 11.08\% to 17.67\% (Table~\ref{tab:capacity}). On the load, increasing JEPA width from eight to twelve raises forecast accuracy with standardized ridge from 34.12\% to 39.75\%. Accurate reconstruction of known states alone provides limited evidence about forecast accuracy.
\begin{minipage}{\linewidth}\centering\small
\captionof{table}{\textbf{Which answers change when we decode the same forecasts differently?} Each model predicts one eight-coordinate code for each of the same 200 tethered-load states. Entries count correct answers out of 200 per property and 800 overall. Both ridge regressions use penalty one. Only the scale of the code supplied to the regression changes.}\label{tab:load-property}
\begin{tabular*}{\linewidth}{@{\extracolsep{\fill}}llrrrrr@{}}\toprule
Decoder & Model & Position & Swing angle & Angular velocity & Boundary & Total\\\midrule
Native & PCA--MLP & 2 & 70 & 34 & 183 & 289\\
& JEPA & 1 & 22 & 19 & 170 & 212\\\midrule
Standardized ridge & PCA--MLP & 0 & 0 & 33 & 118 & 151\\
& JEPA & 16 & 61 & 9 & 187 & 273\\\midrule
Unscaled ridge & PCA--MLP & 28 & 71 & 33 & 183 & 315\\
& JEPA & 15 & 60 & 10 & 187 & 272\\\bottomrule
\end{tabular*}\end{minipage}\par
\paragraph{Sensitivity to the distribution of questions.} In the tethered-load experiment each property accounts for one quarter of the questions. We reweight the same forecasts in Table~\ref{tab:load-property} to study how a change in the mix of requests would affect individual accuracy. Suppose a fraction $t$ of questions concern angular velocity and the other three properties share the remaining weight equally. Within each property we continue to weight the 200 states equally. With standardized ridge, JEPA gains $16+61+69=146$ answers across the other properties and loses 24 on velocity. Its advantage in percentage points is $100[146(1-t)/3-24t]/200$. This expression gives 15.25 points at $t=1/4$ and vanishes at $t=146/218\simeq0.670$. Thus the relative value of the two forecasts changes with the required property even when the agent uses an identical decoder training procedure. This is a descriptive reweighting of the forecast-reuse sample. Estimating the effect of an acquisition policy additionally requires knowing which states the policy assigns to the predictor within each property.
\paragraph{Ridge regularization in principal coordinates.} Let $w_j$ denote column $j$ of $W$ in the standardized target space. Its direction in the original units is $S w_j$. Consider the centered PCA training codes. For a nonconstant component with training standard deviation $s_j$, standardization produces a column with squared norm $n$, the number of fitting examples. Orthogonality of the principal components makes the ridge regressions separable. With penalty $\lambda$, the coefficient vector for predicting the original target from standardized component $j$ is $s_j n S w_j/(n+\lambda)$. Applying it to a standardized forecast $\hat z_j/s_j$ cancels $s_j$. Thus in exact arithmetic the ridge decoder shrinks each nonzero-variance contribution to the centered reconstruction by the same factor $n/(n+\lambda)$ relative to inverse PCA. For 150 physical training futures and $\lambda=1$, the factor is $150/151$. A direction with zero training variance has no fitted slope. The eight-coordinate training codes have numerical rank seven for the arm and six for the load. The derivation assumes exact orthogonality and positive variance on the retained directions. It describes the penalty on that subspace. The property counts locate the changes in accuracy but cannot attribute individual threshold crossings to particular coordinates.
\paragraph{Sensitivity to the choice of ridge penalty.} Fitting ridge on unstandardized PCA codes multiplies the contribution of component $j$ by $n s_j^2/(n s_j^2+\lambda)$. At a fixed positive penalty, this attenuates low-variance directions more strongly. At $\lambda=0$, both parameterizations recover the inverse PCA map on the span of the fitting codes. This distinction matters when comparing decoders. Removing standardization while keeping the numerical penalty fixed also changes the relative regularization of the components. We fit both maps to the same training codes with $\lambda=1$ and apply them to frozen forecasts (Appendix~\ref{app:cpu}).
\paragraph{Reference for answering all properties.} Under independent correctness events with property accuracies $p_1,\ldots,p_m$, the probability of answering all properties correctly is $\prod_j p_j$. Each property appears once per state, so their arithmetic mean equals individual accuracy $p$. The arithmetic--geometric mean inequality gives $\prod_j p_j\leq p^m$. Thus $p^m$ is an upper bound under independence and equals the independent probability only when the rates coincide. For true arm codes with ridge decoding, PCA recovers 956 of 1,200 answers. The equal-rate reference is $(956/1200)^6=25.57\%$, compared with 20.50\% observed. Unequal property difficulty alone can reduce the independent reference. Using the six observed rates gives 19.38\%. We resample entire trajectories with both horizons together and recompute the joint score and the product of property rates in each of 5,000 bootstrap draws. We report percentile intervals for their paired difference.
\section{CPU measurements and sensitivity analyses}\label{app:cpu}
\subsection{CPU profiles for the eleven matched predictors}\label{app:matched-profile}
\paragraph{Reconstructed workloads.} We recover 876 Plancraft, 497 ScienceWorld and 689 CLEVRER development examples and use the original signed hashes. For inference timing we use 496 Plancraft and 194 ScienceWorld evaluation inputs. On CLEVRER we time development inputs without rescoring them. For each physical system we regenerate 75 fitting trajectories, each with two horizons and two intervention conditions, and time forecasts on 50 evaluation inputs. The load split matches all 25 recorded development group identifiers. For the arm, the seeded partition initially matches 19 of 25 archived development groups. We exclude all 25 archived development groups from fitting. We cannot verify the original arm fitting split. Ridge reproduces 496 of 496 archived Plancraft answers and 193 of 194 ScienceWorld answers. The corresponding Extra Trees counts are 474 and 189. The regenerated physical predictions differ numerically from the archive. Accordingly, we use the refits only for profiling. Table~\ref{tab:cpu-matched} pairs costs and archived scores by design, without assuming identical fitted weights.
\paragraph{Timing protocol.} We use Windows, Python 3.12.16, NumPy 2.5.5 and scikit-learn 1.9.1 on a 3.20 GHz Intel Core i7-8700. Each worker runs on one logical CPU with one numerical thread. Workers can run concurrently. JEPA uses NumPy, while the other families use scikit-learn. We retain three trials per design and workload in one process, using the last complete run when scheduling duplicates a job. Fitting includes scaling and residual updates. The mixed ensemble uses the sequences in Table~\ref{tab:res-mixed} without charging for selection. In 48 of 165 trials, at least one MLP fit issues a convergence warning at the iteration limit. We retain the specified limit. We repeat fast fits to accumulate 125 ms of process CPU time or 512 fits, whichever comes first. After 12 warm-up forecasts we time 256 individual calls for wall latency and run separate batches for at least 250 ms of process CPU time. Each call includes scaling, prediction and target decoding. Observation encoding, simulator execution, tool selection, answer lookup and hosted calls are excluded. We take the median across trials for each workload. Across the 55 profiles the median ratio of maximum to minimum per-call CPU time is 1.38. The profiles measure implementation costs on this host, including library overhead. Small cost differences need not persist on a different system.
\par\smallskip\noindent\begin{minipage}{\linewidth}\centering\small
\captionof{table}{\textbf{CPU cost of matched predictors and archived fallback accuracy.} We sum fitting CPU seconds across five workloads and report the largest process peak working set in MiB, including libraries and arrays. Forecast CPU time weights workload medians by the original call counts. Accuracy pools the same 100,296 calls. Four-stage fits carry the suffix (4).}\label{tab:cpu-matched}
\begin{tabular}{@{}lrrrr@{}}\toprule
Predictor & Fit (CPU s) & Peak (MiB) & Forecast (CPU $\mu$s) & Accuracy (\%)\\\midrule
JEPA & 10.34 & 148.9 & 61.26 & 33.20\\
JEPA (4) & 39.58 & 150.1 & 211.71 & 35.62\\
Ridge & 0.062 & 152.7 & 307.31 & 32.49\\
MLP & 12.55 & 151.1 & 435.39 & 37.14\\
PCA--MLP & 10.86 & 152.7 & 571.66 & 35.72\\
Ridge (4) & 0.233 & 153.2 & 1002.37 & 32.17\\
MLP (4) & 38.47 & 153.8 & 1670.85 & 35.79\\
PCA--MLP (4) & 41.39 & 156.2 & 2813.56 & 34.92\\
Extra Trees & 12.75 & 273.5 & 12300.49 & 35.86\\
Mixed (4) & 35.91 & 322.9 & 17419.28 & 34.00\\
Extra Trees (4) & 114.72 & 605.0 & 67896.97 & 35.96\\
\bottomrule\end{tabular}\end{minipage}\par\smallskip
\paragraph{From call costs to mean CPU demand.} Let $n_{\pi,w}$ count calls on workload $w$ under policy $\pi$ pooled over the seven budgets and let $\tilde c_{f,w}$ be the median measured CPU time per forecast. Requests resolved by tools, abstentions and acquisition failures contribute no forecast time but remain in the denominator. We therefore estimate mean demand by $\sum_w n_{\pi,w}\tilde c_{f,w}/83{,}160$ for each policy (Equation~\eqref{eq:cpu-demand}). Table~\ref{tab:demand-detail} gives the inputs for Section~\ref{sec:conclusion}. We use unrounded times in the calculation.
\par\medskip\noindent\begin{minipage}{\linewidth}\centering\small
\captionof{table}{\textbf{Workloads for the illustrative CPU budget.} The first two numerical columns count archived calls. The remaining columns give CPU time per forecast in $\mu\mathrm{s}$ for the refitted predictors. Parentheses indicate stages.}\label{tab:demand-detail}
\begin{tabular}{@{}lrrrrr@{}}\toprule
Workload & Direct LLM & Frequency & JEPA (1) & JEPA (4) & MLP (1)\\\midrule
Plancraft & 19,620 & 32,124 & 65.7 & 217.9 & 436.2\\
ScienceWorld & 8,482 & 12,984 & 65.7 & 232.4 & 352.1\\
CLEVRER & 8,148 & 15,504 & 46.7 & 178.7 & 496.0\\
Robotic arm & 1,094 & 696 & 72.3 & 210.1 & 536.7\\
Tethered load & 948 & 696 & 60.7 & 222.2 & 513.7\\\bottomrule
\end{tabular}\end{minipage}\par
\paragraph{Reuse opportunity.} Within each physical system, policy, acquisition model, prompt condition and budget, we count distinct trajectory and horizon pairs. Direct LLM selection requires 560 arm and 546 load forecasts under this rule. Frequency requires 384 and 444. Together these give 1,934 distinct forecasts for 3,434 calls. This count assumes that every subsequent request for the same forecast can retrieve it. The reduction measures forecasts that could be avoided, since we did not time cache access or execution with caching.
\paragraph{Latency and error diagnostics.} On the tethered load, the medians across trials of the median and 95th-percentile wall latencies are 63.5 and 100.8 $\mu\mathrm{s}$ for single-stage JEPA and 531.2 and 1,546.6 $\mu\mathrm{s}$ for the single-stage MLP. Accuracy can also hide differences in error magnitude. On the eleven distinct load angular velocity questions in the original fallback study, single-stage Extra Trees and PCA--MLP each meet tolerance on six. Their mean absolute errors are 0.0240 and 0.0285 rad/s, respectively, and their root mean squared errors are 0.0316 and 0.0406 rad/s. These counts concern distinct questions before weighting by fallback use. The 200 load states in the reuse study form a separate sample.
\subsection{Synthetic timing control for the physical JEPA architecture}
We also benchmark the single-stage JEPA architecture on synthetic inputs with the same dimensions as the physical reuse study. Each of eleven observations contributes eight encoded coordinates to a predictor with 64 hidden units. Table~\ref{tab:profile} reports elapsed times for this separate control. Differences in workloads, software and timing procedures preclude a direct comparison with Table~\ref{tab:cpu-matched}.
\par\smallskip\noindent\makebox[\linewidth][c]{\begin{minipage}{.6\linewidth}
\centering\small
\captionof{table}{\textbf{Cost of fitting and using one physical JEPA model.} Each entry is the median of five independent processes with synthetic inputs. Forecast time includes native decoding. Peak memory includes the Python runtime.}\label{tab:profile}
\begin{tabular*}{\linewidth}{@{\extracolsep{\fill}}lrr@{}}\toprule
Measurement & Arm & Load\\\midrule
Trainable parameters & 6,936 & 6,940\\
Weight storage (bytes) & 55,488 & 55,520\\
Time to fit 150 examples (s) & 0.345 & 0.354\\
Time per forecast ($\mu$s) & 25.6 & 25.8\\
Peak memory (MiB) & 31.35 & 31.55\\\bottomrule
\end{tabular*}\end{minipage}}\par\smallskip
\paragraph{Parameter count.} Let $d$ be the number of state coordinates and $d_c$ the dimension of the auxiliary vector $\mathbf c$. The shared affine encoder contains $8(d+1)$ parameters, including biases. Eleven encoded frames and $d_c$ auxiliary inputs feed a hidden layer with $64(88+d_c+1)$ parameters. The prediction head has $8(64+1)$ parameters and the decoder has $9d$. The sum gives 6,936 for the arm $(d=8,d_c=9)$ and 6,940 for the load $(d=12,d_c=8)$. We count each shared weight once. The moving target encoder and optimizer state are needed only during training. Multiplying the deployed counts by eight gives the byte totals in Table~\ref{tab:profile}.
\paragraph{Timing and memory.} We run five fresh processes per system on a 3.20 GHz Intel Core i7-8700 with Windows, Python 3.12.16 and NumPy 2.3.5. We restrict numerical libraries to one thread. Each process creates 150 synthetic examples from standard normal draws with seed 41. Their dimensions match the physical forecast-reuse study. We time initialization and 120 epochs with batches of 32, giving 600 updates. After 100 warm-up calls we divide elapsed time for 10,000 individual predictions by 10,000. Each call includes the online encoder, predictor and native decoder. We report medians across processes. The peak working set includes the interpreter, NumPy, arrays and training workspace. These timings isolate the local model from feature extraction, simulator execution, network access and answer scoring. The original Codespace runs establish the hardware class used for the experiments. The separate benchmark allows readers to measure the same operations on their own hardware.
\subsection{Pretrained representations and observed motion}
We encode text with frozen, quantized all-MiniLM-L6-v2~\citep{minilmqa} (22,972,370 ONNX bytes), sum chunk representations and normalize each 384-dimensional vector. We fit a 64-component PCA basis on distinct development strings and normalize projections for inputs and candidate targets. For CLEVRER, we sample twelve evenly spaced observed frames and order up to sixteen objects by identifier. We append 32 principal components fitted to development traces of presence, visibility, position, orientation, velocity and angular velocity. We refit all eleven variants and retain the original physical predictions. With pretrained text alone, four-stage JEPA answers 6,558 of 23,652 CLEVRER calls correctly. Adding motion corrects 4,288 errors and introduces 2,508 ($+7.53$ pp, 95\% CI $[-1.18,16.38]$). The interval for the combined change from hashing to pretrained text and motion excludes zero. The interval for adding motion to pretrained text includes zero.
\paragraph{Sensitivity to input features.} Direct predictors retain the single-stage lead on the three discrete and text tasks with pretrained features (Table~\ref{tab:features}). Four-stage JEPA reaches 21.24\% on CLEVRER with signed hashes, 27.73\% with pretrained text and 35.25\% with text and motion. The combined gain of 14.01 pp ($[5.74,22.12]$) reflects 5,742 corrections and 2,428 new errors. For four-stage JEPA, replacing the text encoder reduces accuracy by 11.54 pp on ScienceWorld. On Plancraft, corrections and newly introduced errors largely offset each other across nearly 21,000 changes (Table~\ref{tab:shift}). The original CLEVRER executor reaches 47.53\% with additional tool evidence, a comparison of entire answerers.
\par\smallskip\noindent\makebox[\linewidth][c]{\begin{minipage}{.62\linewidth}
\centering\small
\captionof{table}{\textbf{Effect of replacing hashed features for four-stage JEPA.} Each row compares answers on the same calls. The new representation uses MiniLM and, on CLEVRER, observed motion. Intervals resample source groups.}\label{tab:shift}
\setlength{\tabcolsep}{2pt}\begin{tabular*}{\linewidth}{@{\extracolsep{\fill}}lrrr@{}}\toprule
Domain & Fixed & Lost & Change in pp [95\% CI]\\\midrule
Plancraft & 11,044 & 9,836 & $+2.33\;[-4.26,8.80]$\\
ScienceWorld & 2,302 & 4,780 & $-11.54\;[-18.90,-4.15]$\\
CLEVRER & 5,742 & 2,428 & $+14.01\;[5.74,22.12]$\\\bottomrule
\end{tabular*}\end{minipage}}\par\smallskip
\par\smallskip\noindent\begin{minipage}{\linewidth}\centering\small
\captionof{table}{\textbf{Accuracy with pretrained features.} The three domain columns report percentages on fixed calls. CLEVRER includes motion. Policy gaps subtract fallback accuracy under frequency-based selection from that under direct LLM selection in percentage points across all four domains, including the unchanged physical predictions.}\label{tab:features}
\begin{tabular*}{\linewidth}{@{\extracolsep{\fill}}llrrrrr@{}}\toprule
Stages & Predictor & Plancraft & ScienceWorld & CLEVRER & Pooled gap & Equal-domain gap\\\midrule
One & Extra Trees & 33.38 & 58.84 & 30.91 & $+0.08$ & $-0.86$\\
& Ridge & 16.77 & 53.12 & 30.71 & $+0.13$ & $-0.24$\\
& MLP & 34.53 & 52.47 & 34.12 & $+0.84$ & $-0.16$\\
& PCA--MLP & 30.92 & 54.39 & 28.67 & $+1.71$ & $-0.09$\\
& JEPA & 32.58 & 51.70 & 29.51 & $-0.54$ & $-1.29$\\\midrule
Four & Extra Trees & 32.92 & 58.84 & 29.93 & $+0.22$ & $-0.89$\\
& Ridge & 17.73 & 54.59 & 27.70 & $+0.33$ & $-0.27$\\
& MLP & 29.64 & 53.48 & 33.74 & $+1.17$ & $-0.26$\\
& PCA--MLP & 26.49 & 53.49 & 28.67 & $+1.37$ & $-0.88$\\
& JEPA & 33.75 & 50.43 & 35.25 & $-0.02$ & $-0.91$\\
& Mixed & 17.43 & 53.42 & 28.20 & $+0.38$ & $-1.12$\\\bottomrule
\end{tabular*}\end{minipage}\par
\subsection{Encoder capacity and decoder scaling}
We vary the number of latent coordinates, multiply the reconstruction term in Equation~\eqref{eq:jepa-objective} by 1, 4, or 16, and test a linear encoder with trainable encoder and decoder weights initialized from PCA. The predictor retains its nonlinear hidden layer. The linear control changes initialization and activation together, so its effect measures their combination. At width eight the training codes from the original JEPA have numerical rank eight on both physical systems. Absolute activation exceeds 0.99 for 51.9\% of arm and 14.7\% of load code entries. Table~\ref{tab:capacity} reports recovery and forecast accuracy for each configuration.
\par\smallskip\noindent\begin{minipage}{\linewidth}\centering\small
\captionof{table}{\textbf{Representation controls with standardized ridge.} Entries give individual accuracy (\%) on known states and forecasts, followed by the number of complete forecasts. The load and arm each have 200 futures. Plancraft has 704. The linear control uses reconstruction weight four.}\label{tab:capacity}
\begin{tabular*}{\linewidth}{@{\extracolsep{\fill}}llrrrlrrr@{}}\toprule
& & \multicolumn{3}{c}{Robotic arm} & & \multicolumn{3}{c}{Tethered load}\\\cmidrule(lr){3-5}\cmidrule(l){7-9}
Width & Encoder & Known & Forecast & Complete & Encoder & Known & Forecast & Complete\\\midrule
8 & PCA & 79.67 & 18.00 & 0 & PCA & 100.00 & 18.88 & 0\\
8 & JEPA $\times1$ & 17.83 & 11.08 & 0 & JEPA $\times1$ & 38.12 & 34.12 & 2\\
8 & JEPA $\times4$ & 17.67 & 11.50 & 0 & JEPA $\times4$ & 43.12 & 34.38 & 1\\
8 & JEPA $\times16$ & 18.08 & 11.25 & 0 & JEPA $\times16$ & 43.25 & 32.12 & 0\\
8 & Linear & 77.67 & 17.67 & 0 & Linear & 100.00 & 37.12 & 0\\
12 & & & & & PCA & 100.00 & 20.38 & 0\\
12 & & & & & JEPA $\times1$ & 47.88 & 39.75 & 3\\
12 & & & & & Linear & 100.00 & 39.62 & 3\\\midrule
& & \multicolumn{3}{c}{Plancraft (PCA--MLP)} & & \multicolumn{3}{c}{Plancraft (JEPA)}\\\cmidrule(lr){3-5}\cmidrule(l){7-9}
8 & PCA & 24.43 & 24.75 & 0 & JEPA $\times1$ & 23.26 & 21.70 & 0\\
16 & PCA & 27.24 & 26.49 & 2 & JEPA $\times1$ & 24.72 & 21.70 & 0\\
32 & PCA & 31.21 & 25.78 & 1 & JEPA $\times1$ & 28.16 & 24.25 & 0\\
64 & PCA & 40.66 & 28.62 & 4 & JEPA $\times1$ & 35.80 & 28.55 & 2\\\bottomrule
\end{tabular*}\end{minipage}\par
\paragraph{Paired decoder comparison.} To isolate the effect of decoding, we hold each model's eight-coordinate forecasts fixed and count how often JEPA corrects an error made by PCA--MLP or loses an answer that PCA--MLP gets right. With the native decoders, JEPA loses 103 correct answers and gains 26. With standardized ridge regression it loses 39 and gains 161, whereas with unstandardized ridge regression it loses 96 and gains 53. The corresponding accuracy differences (JEPA minus PCA--MLP) are $-9.625$ pp $[-12.25,-6.75]$, $+15.25$ pp $[11.62,19.00]$ and $-5.375$ pp $[-8.625,-2.125]$, with 95\% grouped bootstrap intervals. Thus changing the decoding procedure alone reverses the ranking on the tethered load.
\paragraph{Reproducibility.} The linked repository provides domain scores, paired counts, encoder diagnostics and the synthetic CPU benchmark. Its verification script recomputes the weighted averages, checks Table~\ref{tab:load-property} and reproduces the ranking change under reweighting. New paired intervals require the original grouped predictions.
\subsection{Uncertainty in the policy and predictor comparisons}\label{app:paired-main}
We compare policies on all requests in the controlled replay and predictors on the calls that reach fallback in the slot-limited study. Table~\ref{tab:paired-main} reports pointwise percentile intervals. For policies we use the 10,000 paired draws in Appendix~\ref{app:mix} (seed 4102). For predictors we resample the source groups with at least one call, retaining both policies and all repeated calls in each sampled group. We recompute the difference in correct counts divided by the total calls in each of 5,000 paired draws per dataset (NumPy PCG64, seed 4103, table order, groups sorted by identifier). The predictor pairs compare the highest observed single-stage accuracy in each family. The intervals condition on these choices and fixed fits, without adjustment for selecting the winners or testing multiple contrasts.
\par\smallskip\noindent\begin{minipage}{\linewidth}\centering\small
\captionof{table}{\textbf{Paired accuracy differences in percentage points.} Positive values favor the first entry. Groups are trajectories or scenes.}\label{tab:paired-main}
\begin{tabular*}{\linewidth}{@{\extracolsep{\fill}}llrrr@{}}\toprule
Evaluation & First minus second & Groups & Difference & 95\% interval\\\midrule
Observed mix & Frequency minus predicted questions & 574 & $1.30$ & $[0.83,1.79]$\\
Observed mix & Frequency minus direct LLM & 574 & $1.73$ & $[1.15,2.34]$\\
Observed mix & Predicted questions minus direct LLM & 574 & $0.43$ & $[0.25,0.62]$\\\midrule
Plancraft & MLP minus PCA--MLP & 289 & $1.16$ & $[-2.92,5.19]$\\
ScienceWorld & Ridge minus JEPA & 100 & $8.57$ & $[2.04,15.22]$\\
CLEVRER & Extra Trees minus PCA--MLP & 100 & $5.32$ & $[-2.65,12.72]$\\
SimPhysQA & PCA--MLP minus Extra Trees & 40 & $14.15$ & $[3.60,25.71]$\\\bottomrule
\end{tabular*}\end{minipage}\par
\subsection{Sensitivity to the CPU allowance and tool slots}\label{app:cost-range}
At allowances of 50, 100, 150 and 200 $\mu\mathrm{s}$ per incoming request, respectively, 2, 3, 4 and 5 of the 22 combinations meet the budget when we pool all seven slot limits. Replacing each workload median by its smallest or largest measured trial gives $87.98$ to $112.57\,\mu\mathrm{s}$ for direct LLM selection with four-stage JEPA. This range describes sensitivity to the observed timings. Applying the same calculation with median costs to the 11,880 requests per policy at each $K$ gives $104.69$, $89.58$, $90.62$, $83.95$, $86.07$, $126.91$ and $103.69\,\mu\mathrm{s}$ at $K=0,1,2,3,4,6,10$, respectively. Both policies with single-stage JEPA remain below $100\,\mu\mathrm{s}$ at every $K$.
\section{Comparison with prior work}\label{app:prior}
\par\medskip\noindent\begin{minipage}{\linewidth}
\centering\small
\captionof{table}{\textbf{What must the agent preserve or acquire before it knows the task?} We contrast the role of a learned prediction, the information available at selection time, and the criterion for a successful answer.}
\label{tab:prior-work}
\begingroup
\setlength{\tabcolsep}{5pt}\renewcommand{\arraystretch}{1.00}
\begin{tabularx}{\textwidth}{@{}>{\raggedright\arraybackslash}p{.208\textwidth}>{\raggedright\arraybackslash}p{.343\textwidth}>{\raggedright\arraybackslash}X@{}}
\toprule
\textbf{Representative work} & \textbf{Prior formulation} & \textcolor{Crimson}{\textbf{Distinction in simulation QA}} \\
\midrule
PlaNet and NeSyS~\citep{hafner2019planet,zhao2026nesys} & Learned dynamics support planning, or neural and symbolic scores jointly rank transitions. & We evaluate learned prediction where the acquired operations leave a question unresolved, holding those operations fixed across predictors. \\
\addlinespace[3pt]
ToolQA and ToolLLM~\citep{zhuang2023toolqa,qin2024toolllm} & The agent knows the question or instruction when it selects tools. & We separate acquisition from execution so the agent must allocate its budget before it knows the request. \\
\addlinespace[3pt]
StreamMem~\citep{yang2025streammem} & A memory budget limits what the agent can retain before a question arrives. & We vary access to computations while preserving the observation available to the agent. \\
\addlinespace[3pt]
I-JEPA and LeWorldModel~\citep{assran2023ijepa,maes2026lewm} & Joint embedding supports prediction in a learned space. LeWorldModel studies efficient planning from pixels. & We train and run compact predictors on CPUs and test which properties a decoder can recover before and after forecasting. \\
\addlinespace[3pt]
CLEVRER and GQA~\citep{yi2020clevrer,hudson2019gqa} & Evaluations test complete option sets or consistency across entailed questions. & We require one forecast to answer questions about distinct properties of a future state, even when the answers do not imply one another. \\
\bottomrule
\end{tabularx}
\endgroup
\end{minipage}\par
\end{document}